\documentclass[letterpaper]{article} 
\usepackage{aaai2027}  
\usepackage[hyphens]{url}  
\usepackage{graphicx} 
\usepackage{natbib}  
\usepackage{caption} 
\usepackage{algorithm}
\usepackage{algorithmic}

\usepackage{newfloat}
\usepackage{listings}
\DeclareCaptionStyle{ruled}{labelfont=normalfont,labelsep=colon,strut=off} 
\floatstyle{ruled}
\newfloat{listing}{tb}{lst}{}
\floatname{listing}{Listing}

\usepackage{booktabs}
\usepackage{lscape}
\usepackage{array}
\usepackage{kotex}
\usepackage{multirow}
\usepackage{tabularray}
\usepackage{amsmath}
\usepackage{amssymb}
\usepackage{arydshln}

\title{LEAN: Lightweight Evidence Extraction for \\ Advanced Context Compression through Goal-aligned Training}
\author{
    Seungyoon Lee\textsuperscript{\rm 1},
    Seongtae Hong\textsuperscript{\rm 1},
    Sungbin Han\textsuperscript{\rm 1},
    Jungseob Lee\textsuperscript{\rm 1}, \\
    Chanjun Park\textsuperscript{\rm 2,}\thanks{Corresponding authors.},
    Heuiseok Lim\textsuperscript{\rm 1,}\footnotemark[1]
}
\affiliations{
    \textsuperscript{\rm 1}Department of Computer Science and Engineering, Korea University\\
    \textsuperscript{\rm 2}Soongsil University\\
    \{dltmddbs100, ghdchlwls123, sungbinhan9039, omanma1928, limhseok\}@korea.ac.kr, chanjun.park@ssu.ac.kr
}

\begin{document}

\maketitle

\begin{abstract}
Effective context compression for Retrieval-Augmented Generation (RAG) requires a careful balance among three competing objectives: preserving evidence for accurate answer generation, achieving substantial context reduction, and minimizing latency introduced by the compression process. However, existing approaches struggle to harmonize these aspects, relying either on heuristic supervision or on large language models (LLMs), which fail to serve sufficient compression and incur considerable latency overhead. In this paper, we introduce LEAN, a lightweight, goal-aligned context compression framework that optimizes this triad of objectives through a tailored reward design and document-level inference. LEAN undergoes supervised warm-up to establish an evidence-aware policy and achieves a favorable balance through goal-aligned reinforcement learning, which employs answer quality and compression rate as a unified feedback signal. Empirical evaluations across various setups show that LEAN consistently achieves competitive RAG performance with high compression rates and extremely low compression latency compared to major baselines. Notably, these benefits become more evident as retrieval depth increases, as it discards a large portion of irrelevant content while maintaining essential cues. Furthermore, evidence-level analyses demonstrate LEAN's capacity to discriminate between supporting evidence and misleading distractors in noise-intensive environments. Our code and model are available at \url{https://github.com/dltmddbs100/LEAN}.
\end{abstract}


\section{Introduction}
Retrieval-augmented generation~(RAG) has emerged as a powerful paradigm for enhancing the capabilities of large language models~(LLMs) by incorporating external knowledge~\cite{lewis2020retrieval,ram2023context,gao2023retrieval,fan2024survey}. By grounding generation in retrieved contexts, RAG mitigates the limitations that arise when models rely solely on their internal parameters. However, as the question becomes more complex, retrieving a larger set of documents to ensure the coverage of the relevant information introduces substantial inference overhead. Moreover, LLMs often struggle to effectively leverage long contexts; as the input context grows, key information in the middle may be overlooked~\cite{shi2023large,liu2024lost}.

To alleviate these limitations, context compression offers a promising solution by compressing retrieved documents into shorter contexts before passing them to the reader LLM~\cite{li2023compressing,verma2024contextual,wu2025lighter,guo2025enhancing}. For context compression to be effective in RAG, it should preserve sufficient evidence supporting the answer while removing unnecessary information. These objectives are inherently intertwined: retaining more context increases the likelihood of covering relevant evidence, whereas aggressive compression reduces the computational cost of the reader but also increases the risk of discarding necessary cues. Furthermore, compression latency constitutes another important dimension. Since a large number of documents can be retrieved, the compressor should be able to process them at low latency. Therefore, an effective compressor must reconcile these three dimensions: distinguishing relevant evidence from noisy context, achieving a high compression rate, and operating efficiently~\cite{do2026loocomp}.

However, due to reliance on heuristic supervision, such as semantic relevance, token importance, or sentence-level evidence labels, existing approaches retain excessive content to avoid losing evidence, thereby failing to navigate the trade-off between accuracy and efficiency~\cite{jiang2024longllmlingua,hwang2025exit}. Moreover, some compressors employ LLMs with billions of parameters or repeatedly process individual segments of the retrieved context~\cite{chevalier2023adapting,yoon2024compact,li2024refiner}. This can induce substantial inference latency and offset the computational savings obtained by compressing the reader input. These limitations become particularly pronounced in multi-hop question answering~(QA), where evidence distributed across multiple documents must be jointly aggregated.

In this paper, we propose LEAN, a lightweight encoder-based compression framework using reinforcement learning. LEAN directly optimizes the quality--compression trade-off while achieving extremely low compression latency through a lightweight encoder architecture. To be specific, we formulate compression as a query-aware sentence-selection policy and warm up the compressor with evidence-level supervision to establish a reliable initial selection policy. Then, we optimize the compressor using a reward that combines the answer quality of the reader LLM with an explicit compression penalty. This objective enables the compressor to learn which information can be removed while maintaining sufficient evidence for accurate generation, rather than relying exclusively on proxy notions of relevance. In addition, LEAN simultaneously predicts decisions for multiple sentences in a single pass over each document, unlike most extractive approaches. This design reduces the number of encoding passes and further amplifies the latency benefits obtained from using a lightweight model.

Our experiments across five open-domain QA benchmarks and varying retrieval depths show that LEAN consistently delivers competitive RAG performance while achieving high compression rates at markedly lower latency. As the number of retrieved documents increases, LEAN removes a larger proportion of irrelevant context while maintaining accuracy, demonstrating its scalability to larger retrieval sets. Through an additional evidence-level analysis, we further demonstrate that LEAN selectively preserves vital information while filtering misleading distractors, rather than achieving a high compression rate through indiscriminate deletion. Our contributions are summarized as follows:

\begin{itemize}
    \item We propose LEAN, a lightweight compressor that directly incorporates goal-aligned feedback signals into the learning objective
    \item We introduce an RL framework for encoder-based extraction that perturbs the encoder's logits via temperature-scaled sampling to create a stochastic action space.
    \item Through systematic experiments across multiple benchmarks, reader scales, and retrieval depths, we demonstrate that LEAN achieves a sufficient compression rate while preserving valid evidence, yielding a favorable trade-off among core dimensions of effectiveness.
\end{itemize}

\section{Related Work}
Context compression has become a practical strategy for improving RAG pipelines by reducing the reader LLM's input length and lowering inference cost~\cite{li2023compressing,chevalier2023adapting,verma2024contextual,wu2025lighter,guo2025enhancing}. Early approaches include soft compression that encodes input contexts into dense representations, but their limited interpretability and reliance on reader-side architectural modifications hinder transfer across RAG pipelines~\cite{mu2023learning,chevalier2023adapting,cheng2024xrag}. Recent work, therefore, favors hard compression, which shortens retrieved contexts by either selectively retaining textual units or reconstructing them into a more compact form. These approaches are broadly divided into abstractive and extractive methods.

Abstractive methods employ generative models to summarize or restructure retrieved documents into a concise  form~\cite{xu2023recomp,wang2023learning,yoon2024compact,li2024refiner,cui2025core}. RECOMP-Abs~\cite{xu2023recomp} trains a T5 model to generate query-conditioned summaries. CompAct~\cite{yoon2024compact} instead employs an instruction-tuned LLM to iteratively compress document segments using self-evaluation to determine whether to process additional information. However, abstractive approaches incur inevitable computational overhead and require multi-stage processing as they process all documents in single context window. Also, compressors may introduce parametric knowledge, weakening the reader's grounding in the retrieved documents.

Instead, extractive methods avoid these risks by retaining important parts of the original documents, thereby preserving the provenance and factual content of the retrieved evidence~\cite{li2023compressing,jiang2024longllmlingua,pan2024llmlingua,hwang2025exit,chirkova2025provence}. They differ in whether they estimate importance using unsupervised signals, such as embedding similarity and perplexity, or supervised signals from relevance labels. LongLLMLingua~\cite{jiang2024longllmlingua} performs token-level compression using question-aware perplexity and token-importance estimates. EXIT~\cite{hwang2025exit} formulates compression as sentence-level decisions and trains a generative compressor using evidence supervision. Provence~\cite{chirkova2025provence} fine-tunes a reranker to perform sentence-level pruning based on token importance. However, due to the absence of ground-truth compression labels, most methods rely on heuristic proxies and often fall short of achieving sufficient compression. In other words, optimizing these local signals does not necessarily produce a desirable balance between accuracy and compression rate.

In contrast, LEAN formulates extraction as a stochastic compression policy, which directly evaluates compression decisions through downstream answer quality and compressed output. We jointly account for correctness and retained context length, enabling the compressor to learn what can be safely removed among evidence candidates.

\section{Methodology}

\subsection{Task Formulation}
Given an input question $q$, a target output $y$, and a set of $k$ retrieved documents $D=\{d_{1}, d_{2},\ldots,d_{k}\}$, our objective is to compress $D$ with respect to $q$ into a compressed context $c$ that preserves the necessary evidence while minimizing the length of $c$. Then $c$ is concatenated with $q$ and passed to a reader LLM, which generates the final answer for $q$. The process involves two key components: a compressor $\pi_\theta(q, D) = c$ and a reader LLM $\mathcal{R}(q,c)=\hat{y}$. Note that we focus exclusively on training the compressor.

\subsection{Training Framework}
Our framework follows a two-stage training procedure: (1) Warm-up Supervised Fine-Tuning to initialize an evidence-aware policy, and (2) Goal-aligned Reinforcement Learning to optimize answer quality and compression rate.

\paragraph{Warm-up Supervised Fine-Tuning}
Directly applying reinforcement learning to the lightweight encoder can result in unstable optimization and degenerate selection policies due to the cold-start problem. To provide a reliable policy for the subsequent stage, we initialize LEAN with supervised fine-tuning, which encourages the compressor to identify relevant evidence in the retrieved contexts.

To be specific, we formulate context compression as sentence-level classification within each retrieved document. For each retrieved
document $d_i \in D$, we split it into a sequence of sentences
$d_i = \{s_{i1}, s_{i2}, \ldots, s_{in_{i}}\}$ and jointly encode the question and
all sentences as a single sequence: [\texttt{CLS}],\, $q$,\, [\texttt{SEP}],\, $s_{i1}$,\, [\texttt{SEP}],\,
\ldots,\, $s_{in_{i}}$,\, [\texttt{SEP}]. This jointly contextualizes every token with respect to the question while requiring only a single encoder pass per document.

To aggregate these token representations into sentence-level
representations, we employ a multi-head attention pooling module. Let $H$ denote the encoder hidden dimension and $M$ the number of pooling heads. Each token hidden state is split into $M$ contiguous slices, allowing each head to operate on an $H/M$-dimensional portion of the hidden state. For head $m$, $\mathbf{h}_t^{(m)}$ denotes the corresponding slice for token $t$, and $\mathbf{v}_m$ is a learned head-specific query vector. The head computes the token saliency score $e_t^{(m)}$ as
\begin{equation}
e_t^{(m)}
=
\frac{
\mathbf{v}_m^{\top}\mathbf{h}_t^{(m)}
}{
\sqrt{H/M}
}
\end{equation}
By normalizing these scores over the tokens within each sentence $s_{ij}$ and using them to compute a weighted average of the corresponding token slices, the compressor determines the relative contribution of each token with respect to the query. This enables the compressor to emphasize token-level evidence and construct a fine-grained sentence representation rather than uniformly averaging all tokens.

Then, the resulting head outputs from all heads are concatenated and transformed by an output projection to obtain the representation $\mathbf{z}_{ij}$ of $s_{ij}$. This integration combines complementary token-level signals captured by different heads into a unified sentence representation. Finally, a linear classifier maps $\mathbf{z}_{ij}$ to the sentence keep probability:
\begin{equation}
p_{ij}
=
\pi_{\theta}
\left(
\mathrm{keep}
\mid q, d_i, s_{ij}
\right)
=
\sigma\!\left(\operatorname{Linear}(\mathbf{z}_{ij})\right)
\in [0,1]
\end{equation}
where $\sigma$ denote the sigmoid function. The supervision signal is derived from a training dataset with sentence-level annotations. We assign $g_{ij}=1$ to supporting sentences and $g_{ij}=0$ otherwise, and optimize the weighted binary cross-entropy loss:
\begin{equation}
\small
\mathcal{L}_{\mathrm{SFT}}
=-\mathbb{E}_{s_{ij} \in d_i}
\left[
w_1 g_{ij}\log p_{ij} + w_0 (1-g_{ij})\log(1-p_{ij})
\right]
\end{equation}
where $w_0$ and $w_1$ are inverse-frequency weights determined by the sentence-label distribution in the training set. We apply this objective across the retrieved documents to train the compressor. Further details of warm-up stage are provided in Appendix A.

\paragraph{Goal-aligned Reinforcement Learning}
While the warm-up stage establishes a reliable initial policy, the reinforcement learning stage aims to achieve more selective pruning by removing additional context without compromising evidence preservation. The selected sentences from all retrieved documents are concatenated and passed to the frozen reader LLM. Then, rewards computed from the compressor decisions and reader outputs provide goal-aligned feedback on answer quality and compression rate.

To this end, we employ REINFORCE Leave-One-Out~(RLOO) algorithm~\cite{ahmadian2024back}. RLOO is a critic-free policy optimization method that estimates the baseline from multiple sampled outputs for the same input, avoiding the need to train a separate value model.

For each input $x=(q,D,y)$, we sample $G$ selection masks $a^{(i)}\sim\pi_\theta(\cdot\mid x)$, obtain reader answers $\hat{y}^{(i)}$ from the resulting compressed contexts, and compute rewards $r^{(i)}$. The advantage estimate $A^{(i)}$ for the $i$-th rollout is then computed by subtracting the average reward of the remaining rollouts in the same group from $r^{(i)}$:
\begin{equation}
A^{(i)}
=
r^{(i)}
-
\frac{1}{G-1}
\sum_{i'\neq i} r^{(i')}.
\end{equation}
We optimize the compressor with the following objective:
\begin{equation}
\mathcal{J}(\theta) = \mathbb{E}_{x,\{a^{(i)}\}_{i=1}^{G}}
\left[\frac{1}{G}\sum_{i=1}^{G}
\frac{A^{(i)}}{|S(D)|}\log\pi_\theta(a^{(i)}\mid x)\right]
\end{equation}
where $S(D)=\{s_{ij}\mid d_i\in D,\,1\le j\le n_i\}$ denotes all sentences in $D$.

\paragraph{Reward Function}
The reward function is designed to reflect the goal of effective compression. The reward consists of an answer-quality term and a compression penalty.

\begin{itemize}
\item \textbf{Exact Match~(EM).} We employ exact match as a binary correctness reward between $\hat{y}$ and $y$:
\begin{equation}
r_{\text{EM}} = \mathbb{I}(\hat{y} = y) = \begin{cases} 1 & \text{if } \hat{y} = y, \\ 0 & \text{otherwise}. \end{cases}
\end{equation}

\item \textbf{F1-score~(F1).} We also use token-level F1 to prevent the model from relying solely on the sparse binary EM signal:
\begin{equation}
r_\mathrm{F1}
=
\frac{
2\cdot \mathrm{Precision}(\hat{y},y)\cdot \mathrm{Recall}(\hat{y},y)
}{
\mathrm{Precision}(\hat{y},y)+\mathrm{Recall}(\hat{y},y)
}\in[0,1],
\end{equation}
where $\mathrm{Precision}(\hat{y},y)$ and $\mathrm{Recall}(\hat{y},y)$ denote token-level precision and recall after normalization.

\item \textbf{Compression Penalty~(CP).} We introduce a compression penalty to favor more compact contexts by penalizing the proportion of sentences the compressor retains. Given a sentence-selection mask $a$ over the retrieved document set $D$, we define the compression penalty as:
\begin{equation}
r_{\mathrm{CP}}
=
r_{\mathrm{F1}}^2
\cdot
\frac{
\sum_{s_{ij}\in\mathcal{S}(D)}
\mathbb{I}(a_{ij}=\mathrm{keep})
}{
|\mathcal{S}(D)|
},
\end{equation}
Importantly, we weight the retained sentence ratio by $r_{\mathrm{F1}}^2$, making the penalty adaptive to answer quality. A fixed compression penalty can dominate the reward when answer quality is low, encouraging premature pruning of necessary evidence. Our adaptive design weakens compression pressure when evidence is insufficient and strengthens it as the reader approaches the gold answer.
\end{itemize}
The final reward for each rollout is defined as a linear combination of these terms:
\begin{equation}
r=r_{\mathrm{EM}}+r_{\mathrm{F1}}-r_{\mathrm{CP}}
\end{equation}

\section{Experimental Setup}

\subsection{Datasets}
\paragraph{Warm-up Phase}
We construct the supervised warm-up dataset from HotpotQA~\cite{yang-etal-2018-hotpotqa} training set, a multi-hop question answering benchmark containing 90,447 samples. Each sample consists of two gold documents that contain the supporting facts, along with eight distractor documents. Since supporting sentences are sparse compared to non-evidence sentences, we retain all positive documents and randomly downsample negative documents to match the number of positives.

Although HotpotQA is well-suited for training multi-hop evidence identification, its supporting fact annotations may not fully capture the evidence patterns required for simpler single-hop questions. To expose the compressor to such cases during warm-up, we further apply answer-span augmentation. Specifically, we relabel a subset of sentences as keep labels when they literally contain the ground-truth span in a gold document, and no annotated positive sentence already covers that answer span. This augmentation helps the compressor recognize sentences that directly contain answers, as well as annotated multi-hop supporting facts.

\paragraph{RL Phase}
Unlike the warm-up stage, which relies on sentence-level gold annotations, the RL stage is performed on a realistic retrieved distribution and does not require gold sentence labels. We construct the RL training set from a mixture of HotpotQA and DPR~\cite{karpukhin-etal-2020-dense} training split of Natural Questions~\cite{kwiatkowski-etal-2019-natural}. For each query, we retrieve the top-5 documents and train the compressor under our reward design. To prevent the reader LLM’s parametric knowledge from obscuring the effect of compression decisions, we exclude a subset that the reader can answer correctly without any retrieved documents. This retains queries whose answers depend on the retrieved documents and therefore provide meaningful learning signals for compression. After filtering, the RL training set contains 70,601 HotpotQA and 47,552 Natural Questions queries. Dataset statistics and details are provided in Appendix B.

\subsection{Models}
Our system consists of three main components: a retriever, a compressor, and a reader LLM. Following previous studies~\cite{hwang2025exit,xu2023recomp}, we use Contriever-MSMARCO~\cite{izacard2021unsupervised} to retrieve top-$k$ documents from the December 2018 Wikipedia corpus~\cite{karpukhin-etal-2020-dense} during the overall pipeline. LEAN is initialized from ModernBERT-base~\cite{warner-etal-2025-smarter}, a lightweight encoder model. For the reader LLM, we evaluate two scales of instruction-tuned models: Llama-3.1-8B-Instruct and Llama-3.3-70B-Instruct~\cite{dubey2024llama}.

\subsection{Training Setup}
We conduct all training on four NVIDIA A100 GPUs. Both stages use an AdamW optimizer and bf16 precision. For warm-up supervised training, we train for one epoch with a learning rate of $2\times10^{-5}$ with label smoothing 0.1, a global batch size of 512 and a maximum sequence length of 512. For reinforcement learning, we train for 10k steps with learning rate of $5\times10^{-6}$ using RLOO with~$G=8$ rollouts per group, top-5 retrieved passages, and Llama-3.1-8B-Instruct as the frozen reader. We use a rollout temperature of $\tau=3$ to mitigate deterministic selection and maintain rollout diversity during training and greedy selection at inference. Further implementation details are provided in Appendix A.

\subsection{Evaluation}
\paragraph{Benchmarks}
Our evaluation includes both single-hop and multi-hop open-domain QA benchmarks: Natural Questions~(NQ)~\cite{kwiatkowski-etal-2019-natural} and TriviaQA~(TQA)~\cite{joshi-etal-2017-triviaqa} for single-hop QA, and HotpotQA~(HQA)~\cite{yang-etal-2018-hotpotqa}, 2WikiMultihopQA~(2Wiki)~\cite{ho-etal-2020-constructing}, and MuSiQue~\cite{trivedi-etal-2022-musique} for multi-hop QA. We use the test set for TQA and development sets for all other datasets.

Beyond downstream QA performance, we also conduct an evidence-level analysis on QuoteSum~\cite{schuster2024semqa}, a semi-extractive QA dataset with human-annotated evidence spans required to answer each question. We use QuoteSum to examine whether the compressor can retain answer-supporting segments while avoiding noise cues that may mislead the reader LLM. To avoid overlap with the NQ dev-set, we use the PAQ subset. The full explanation of QuoteSum and evaluation is provided in Appendix C.

\paragraph{Metrics}
For each QA benchmark, we report four metrics covering the key desiderata of effective compression. We measure answer quality using Exact Match~(EM) and token-level F1 of the reader LLM’s answer generated from the compressed context. These metrics assess whether the compressed context preserves sufficient evidence for the reader to generate the correct answer. For compression efficiency, we use Compression Rate~(CR), defined as the reduction in input token count, and for latency, we measure the wall-clock time required by the compressor per query. For faithful comparison, CR is computed using the reader LLM’s tokenizer, reflecting the actual number of tokens consumed by the reader. All compressors are evaluated on the same hardware using the same batch size whenever batching is supported.

\begin{table*}[t!]
\centering
\small
\setlength{\tabcolsep}{3.2pt}
\renewcommand{\arraystretch}{1.1}
\begin{tabular}{lll@{}p{3mm}@{}*{5}{ccc}}
\toprule
\multirow{2}{*}{}
& \multirow{2}{*}{\textbf{Method}}
& \multirow{2}{*}{\textbf{Size}}
&
& \multicolumn{3}{c}{\textbf{NQ}}
& \multicolumn{3}{c}{\textbf{TQA}}
& \multicolumn{3}{c}{\textbf{HQA}}
& \multicolumn{3}{c}{\textbf{2Wiki}}
& \multicolumn{3}{c}{\textbf{MuSiQue}} \\
\cmidrule(lr){5-7}
\cmidrule(lr){8-10}
\cmidrule(lr){11-13}
\cmidrule(lr){14-16}
\cmidrule(lr){17-19}
& & & &
\textbf{EM} & \textbf{CR} & \textbf{Lat.}
& \textbf{EM} & \textbf{CR} & \textbf{Lat.}
& \textbf{EM} & \textbf{CR} & \textbf{Lat.}
& \textbf{EM} & \textbf{CR} & \textbf{Lat.}
& \textbf{EM} & \textbf{CR} & \textbf{Lat.} \\
\midrule

\multicolumn{10}{l}{\textbf{Llama-3.1-8B}}
& \multicolumn{9}{r}{\textit{Top-5}} \\
\midrule

& \textit{Raw} & -
&
& 32.60 & 0.0 & -
& 58.85 & 0.0 & -
& 28.09 & 0.0 & -
& 17.82 & 0.0 & -
& 4.63 & 0.0 & - \\

\multirow{4}{*}{\rotatebox[origin=c]{90}{$>1\mathrm{B}$}}
& CompAct & 7B
&
& \textbf{32.13} & \textbf{88.8} & 324.2
& 57.65 & \textbf{88.9} & 308.2
& 28.59 & \textbf{89.4} & 310.2
& 16.44 & 90.7 & 290.8
& 4.84 & 88.9 & 319.5 \\

& Refiner & 7B
&
& 31.21 & 81.7 & 511.9
& 57.26 & 84.2 & 494.5
& 27.83 & 89.1 & 313.0
& 15.65 & \textbf{91.7} & 243.7
& 4.43 & \textbf{90.6} & 285.7 \\

& LongLLMLingua & 7B
&
& 29.78 & 47.8 & 316.9
& \textbf{58.22} & 48.2 & 312.9
& 27.59 & 47.4 & 318.5
& \textbf{17.16} & 47.2 & 326.9
& 4.14 & 48.4 & 315.5 \\

& EXIT & 2B
&
& 30.88 & 68.0 & \textbf{41.5}
& 57.47 & 74.8 & \textbf{41.5}
& \textbf{28.63} & 76.7 & \textbf{44.7}
& 15.63 & 81.9 & \textbf{46.3}
& \textbf{4.88} & 81.1 & \textbf{42.8} \\

\cdashline{1-19}[1.5pt/2pt]

\multirow{4}{*}{\rotatebox[origin=c]{90}{$<1\mathrm{B}$}}
& RECOMP-Abs & 0.8B
&
& 31.93 & \textbf{91.7} & 48.9
& 52.75 & \textbf{93.5} & 41.3
& 24.62 & 87.9 & 97.4
& \textbf{17.65} & 89.3 & 97.2
& \textbf{4.76} & 86.8 & 95.7 \\

& Provence & 0.4B
&
& 32.11 & 68.9 & 4.9
& \textbf{58.46} & 70.8 & 5.3
& 27.28 & 76.6 & 5.4
& 15.00 & 80.7 & 5.5
& 4.36 & 82.8 & 5.3 \\

& RECOMP-Ext & 0.2B
&
& \textbf{33.00} & 90.3 & 2.4
& 55.86 & 90.7 & 2.5
& 23.65 & \textbf{90.2} & 2.5
& 12.72 & 90.1 & 2.7
& 4.30 & 90.1 & 2.5 \\

& LEAN (Ours) & 0.1B
&
& 30.91 & 83.1 & \textbf{0.5}
& 57.07 & 86.3 & \textbf{0.5}
& \textbf{28.20} & 87.5 & \textbf{0.5}
& 15.85 & \textbf{92.7} & \textbf{0.5}
& 4.41 & \textbf{92.6} & \textbf{0.5} \\

\midrule
\multicolumn{19}{r}{\textit{Top-20}} \\
\midrule

& \textit{Raw} & -
&
& 33.26 & 0.0 & -
& 61.15 & 0.0 & -
& 29.57 & 0.0 & -
& 20.53 & 0.0 & -
& 5.07 & 0.0 & - \\

\multirow{4}{*}{\rotatebox[origin=c]{90}{$>1\mathrm{B}$}}
& CompAct & 7B
&
& \textbf{33.20} & \textbf{96.4} & 792.8
& 58.11 & \textbf{96.6} & 698.7
& 29.05 & \textbf{96.3} & 969.8
& 17.24 & 96.6 & 1035.0
& 4.72 & \textbf{95.6} & 1376.7 \\

& Refiner & 7B
&
& 27.85 & 89.9 & 2208.2
& 56.17 & 92.6 & 1969.3
& 26.67 & 95.8 & 1338.0
& 16.29 & \textbf{96.7} & 1031.5
& 4.45 & 95.2 & 1553.0 \\

& LongLLMLingua & 7B
&
& 32.39 & 52.6 & 1292.0
& \textbf{60.54} & 52.5 & 1303.3
& 29.87 & 52.8 & 1364.8
& \textbf{19.92} & 52.8 & 1389.4
& 5.01 & 52.5 & 1334.0 \\

& EXIT & 2B
&
& 31.77 & 72.1 & \textbf{168.4}
& 58.52 & 81.1 & \textbf{168.1}
& \textbf{30.32} & 85.4 & \textbf{180.8}
& 17.22 & 89.2 & \textbf{188.0}
& \textbf{5.75} & 85.6 & \textbf{173.6} \\

\cdashline{1-19}[1.5pt/2pt]

\multirow{4}{*}{\rotatebox[origin=c]{90}{$<1\mathrm{B}$}}
& RECOMP-Abs & 0.8B
&
& 32.57 & \textbf{97.9} & 54.7
& 53.65 & \textbf{98.4} & 43.7
& 25.56 & 96.9 & 101.3
& 16.86 & 97.3 & 98.1
& 4.51 & 96.6 & 101.7 \\

& Provence & 0.4B
&
& \textbf{32.95} & 74.4 & 20.0
& \textbf{59.69} & 77.3 & 21.1
& 28.95 & 83.1 & 21.8
& 16.83 & 84.6 & 22.3
& 5.48 & 85.4 & 21.3 \\

& RECOMP-Ext & 0.2B
&
& 31.54 & 97.6 & 9.7
& 55.39 & 97.9 & 10.0
& 22.48 & \textbf{97.6} & 10.2
& 11.79 & \textbf{97.7} & 10.8
& 3.64 & \textbf{97.6} & 9.9 \\

& LEAN (Ours) & 0.1B
&
& 32.19 & 88.1 & \textbf{2.0}
& 57.98 & 92.2 & \textbf{2.0}
& \textbf{30.65} & 94.3 & \textbf{2.0}
& \textbf{17.67} & 97.3 & \textbf{2.1}
& \textbf{5.96} & 95.5 & \textbf{2.0} \\

\midrule
\multicolumn{10}{l}{\textbf{Llama-3.3-70B}}
& \multicolumn{9}{r}{\textit{Top-5}} \\
\midrule

& \textit{Raw} & -
&
& 34.27 & 0.0 & -
& 64.70 & 0.0 & -
& 34.09 & 0.0 & -
& 24.17 & 0.0 & -
& 7.07 & 0.0 & - \\

\multirow{4}{*}{\rotatebox[origin=c]{90}{$>1\mathrm{B}$}}
& CompAct & 7B
&
& \textbf{32.13} & \textbf{88.8} & 324.2
& 61.17 & \textbf{88.9} & 308.2
& 33.69 & \textbf{89.4} & 310.2
& 22.65 & 90.7 & 290.8
& 6.72 & 88.9 & 319.5 \\

& Refiner & 7B
&
& 31.30 & 81.7 & 511.9
& 62.24 & 84.2 & 494.5
& 33.69 & 89.1 & 313.0
& 24.36 & \textbf{91.7} & 243.7
& 6.16 & \textbf{90.6} & 285.7 \\

& LongLLMLingua & 7B
&
& 31.02 & 47.8 & 316.9
& \textbf{63.24} & 48.2 & 312.9
& 32.76 & 47.4 & 318.5
& 22.58 & 47.2 & 326.9
& 6.21 & 48.4 & 315.5 \\

& EXIT & 2B
&
& 32.02 & 68.0 & \textbf{41.5}
& 62.34 & 74.8 & \textbf{41.5}
& \textbf{34.14} & 76.7 & \textbf{44.7}
& \textbf{26.17} & 81.9 & \textbf{46.3}
& \textbf{6.79} & 81.1 & \textbf{42.8} \\

\cdashline{1-19}[1.5pt/2pt]

\multirow{4}{*}{\rotatebox[origin=c]{90}{$<1\mathrm{B}$}}
& RECOMP-Abs & 0.8B
&
& 31.91 & \textbf{91.7} & 48.9
& 54.07 & \textbf{93.5} & 41.3
& 27.24 & 87.9 & 97.4
& 20.13 & 89.3 & 97.2
& 4.96 & 86.8 & 95.7 \\

& Provence & 0.4B
&
& \textbf{33.55} & 68.9 & 4.9
& \textbf{64.00} & 70.8 & 5.3
& 33.17 & 76.6 & 5.4
& 23.18 & 80.7 & 5.5
& 6.00 & 82.8 & 5.3 \\

& RECOMP-Ext & 0.2B
&
& 32.65 & 90.3 & 2.4
& 60.77 & 90.7 & 2.5
& 28.20 & \textbf{90.2} & 2.5
& 18.73 & 90.1 & 2.7
& 5.79 & 90.1 & 2.5 \\

& LEAN (Ours) & 0.1B
&
& 32.02 & 83.1 & \textbf{0.5}
& 63.86 & 86.3 & \textbf{0.5}
& \textbf{34.65} & 87.5 & \textbf{0.5}
& \textbf{27.64} & \textbf{92.7} & \textbf{0.5}
& \textbf{6.97} & \textbf{92.6} & \textbf{0.5} \\

\midrule
\multicolumn{19}{r}{\textit{Top-20}} \\
\midrule

& \textit{Raw} & -
&
& 39.10 & 0.0 & -
& 68.96 & 0.0 & -
& 38.39 & 0.0 & -
& 31.49 & 0.0 & -
& 9.50 & 0.0 & - \\

\multirow{4}{*}{\rotatebox[origin=c]{90}{$>1\mathrm{B}$}}
& CompAct & 7B
&
& 32.91 & \textbf{96.4} & 792.8
& 61.23 & \textbf{96.6} & 698.7
& 32.65 & \textbf{96.3} & 969.8
& 22.41 & 96.6 & 1035.0
& 6.37 & \textbf{95.6} & 1376.7 \\

& Refiner & 7B
&
& 29.10 & 89.9 & 2208.2
& 61.32 & 92.6 & 1969.3
& 31.84 & 95.8 & 1338.0
& 24.99 & \textbf{96.7} & 1031.5
& 6.52 & 95.2 & 1553.0 \\

& LongLLMLingua & 7B
&
& \textbf{35.70} & 52.6 & 1292.0
& \textbf{67.39} & 52.5 & 1303.3
& \textbf{37.07} & 52.8 & 1364.8
& \textbf{28.36} & 52.8 & 1389.4
& \textbf{8.54} & 52.5 & 1334.0 \\

& EXIT & 2B
&
& 34.53 & 72.1 & \textbf{168.4}
& 64.52 & 81.1 & \textbf{168.1}
& 35.81 & 85.4 & \textbf{180.8}
& 27.82 & 89.2 & \textbf{188.0}
& 7.67 & 85.6 & \textbf{173.6} \\

\cdashline{1-19}[1.5pt/2pt]

\multirow{4}{*}{\rotatebox[origin=c]{90}{$<1\mathrm{B}$}}
& RECOMP-Abs & 0.8B
&
& 32.42 & \textbf{97.9} & 54.7
& 55.06 & \textbf{98.4} & 43.7
& 28.16 & 96.9 & 101.3
& 19.20 & 97.3 & 98.1
& 4.94 & 96.6 & 101.7 \\

& Provence & 0.4B
&
& \textbf{35.65} & 74.4 & 20.0
& \textbf{65.81} & 77.3 & 21.1
& 34.22 & 83.1 & 21.8
& 24.44 & 84.6 & 22.3
& 7.82 & 85.4 & 21.3 \\

& RECOMP-Ext & 0.2B
&
& 30.83 & 97.6 & 9.7
& 60.33 & 97.9 & 9.9
& 26.90 & \textbf{97.6} & 10.2
& 17.48 & \textbf{97.7} & 10.8
& 4.74 & \textbf{97.6} & 9.9 \\

& LEAN (Ours) & 0.1B
&
& 33.57 & 88.1 & \textbf{2.0}
& 63.86 & 92.2 & \textbf{2.0}
& \textbf{36.88} & 94.3 & \textbf{2.0}
& \textbf{28.55} & 97.3 & \textbf{2.1}
& \textbf{7.88} & 95.5 & \textbf{2.0} \\

\bottomrule
\end{tabular}
\caption{Performance of compression methods across different readers and retrieval depths. CR is in percentage and Latency~(Lat.) is reported in units of 10ms. We report extended results, including F1 score and confidence interval, in Appendix D.}
\label{tab:main}
\end{table*}

\begin{figure*}[t]
\centering
\includegraphics[width=0.95\textwidth]{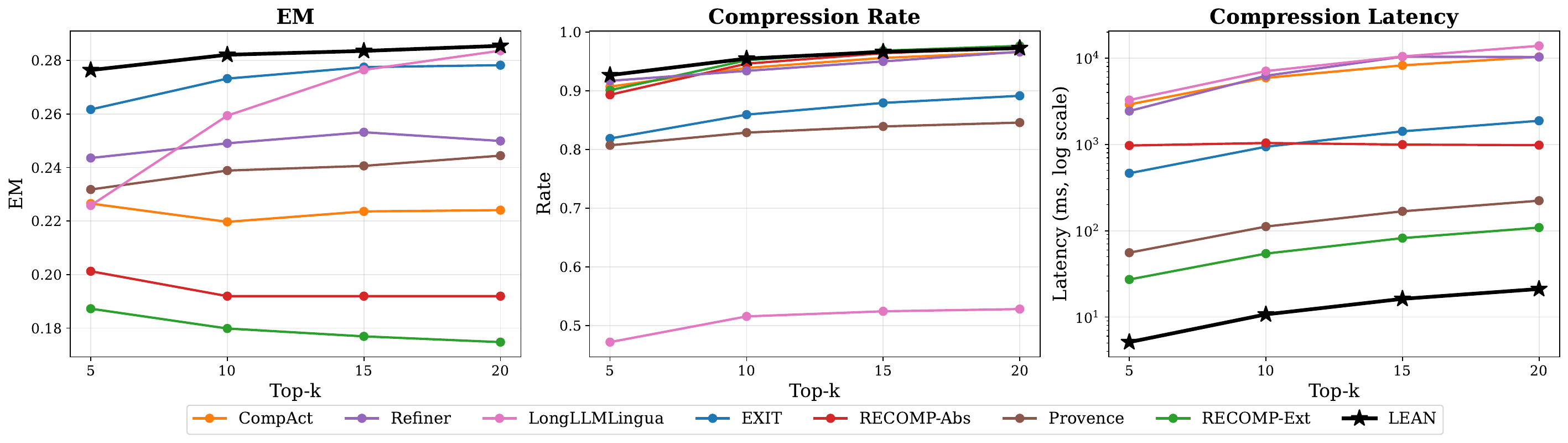}
\caption{Performance on 2Wiki across different Top-$k$ values~(5, 10, 15, 20) using Llama-3.3-70B-Instruct as the reader, comparing EM, CR, and compression latency between baselines and LEAN.}
\label{fig:scale}
\end{figure*}

\subsection{Baselines}
We compare LEAN against the following context compression methods. \textbf{1) Raw} serves as the uncompressed baseline by directly feeding the top-$k$ retrieved passages to the reader LLM. For abstractive methods, \textbf{2) RECOMP-Abs}~\cite{xu2023recomp} uses a T5-large summarizer trained for NQ, TQA, and HQA, with the HQA checkpoint reused for 2Wiki and MuSiQue; \textbf{3) CompAct}~\cite{yoon2024compact} performs Mistral-7B-based iterative segment-wise compression; and \textbf{4) Refiner}~\cite{li2024refiner} uses a Llama-2-7B-based compressor. For extractive methods, \textbf{5) RECOMP-Ext}~\cite{xu2023recomp} employs a Contriever-based sentence extractor that keeps the most query-relevant sentences, using the same checkpoint protocol as RECOMP-Abs; \textbf{6) LongLLMLingua}~\cite{jiang2024longllmlingua} performs token-level extraction using Llama-2-7B; \textbf{7) EXIT}~\cite{hwang2025exit} uses a Gemma-2B-it-based compressor for sentence-level keep/drop decisions; and \textbf{8) Provence}~\cite{chirkova2025provence} fine-tunes a DeBERTa-v3 reranker as a sentence pruner. For all baselines, we adopt the hyperparameters recommended in their original papers.

\section{Results \& Analysis}
Table~\ref{tab:main} shows the performance of all compression methods across five QA benchmarks in three essential dimensions. In most cases, context compression is not free: high compression rates incur some accuracy degradation. Methods with low CR remain relatively close to \textit{Raw}, whereas more aggressive compression makes it increasingly difficult to preserve the evidence required for correct answers. Note that absolute accuracy alone is therefore insufficient, and baselines should be compared at similar compression levels.

\subsection{Main Results}
LEAN offers a favorable trade-off between accuracy and compression rate across reader scales. While the performance of baselines varies with the amount of retained context, LEAN consistently delivers robust answer quality at top-tier compression rates across evaluation settings. This pattern also holds for benchmarks and reader configurations that are not used for training.

This advantage is particularly pronounced on multi-hop QA, where relevant evidence should be aggregated across multiple documents. RECOMP-Ext attains a high compression rate but suffers performance degradation, achieving only 23.65 EM on HQA and 12.72 EM on 2Wiki at top-5 with the 8B reader. RECOMP-Abs exhibits a similar decline on multi-hop QA, while Provence retains more context yet still fails to generalize reliably. LEAN also remains highly competitive with larger 2B--7B compressors. Across top-20 setups on HQA, 2Wiki, and MuSiQue, LEAN surpasses most baselines in terms of EM along with high compression rates. Although LongLLMLingua occasionally reaches comparable EM, this stems from lower CR of 47--53.

LEAN also exhibits a marked latency benefit, requiring only 0.5 and 2.0 $(\times 10\ \mathrm{ms})$ at top-5 and top-20, respectively. This is significantly faster than LLM-based compressors and about five times faster than the second-fastest baseline.

\begin{table}[t]
\centering
\small
\setlength{\tabcolsep}{1.5mm}
\begin{tabular}{lccccc}
\toprule
\multirow{2}{*}{\textbf{Method}}
& \multirow{2}{*}{\textbf{Lat.}}
& \multicolumn{2}{c}{\textbf{QCE}}
& \multicolumn{2}{c}{\textbf{CES}} \\
\cmidrule(lr){3-4}
\cmidrule(lr){5-6}
& & \textbf{EM} & \textbf{F1} & \textbf{EM} & \textbf{F1} \\
\midrule

\multicolumn{6}{l}{\textit{Top-5}} \\
\midrule
CompAct         & 310.6 & \textbf{0.939} & \textbf{0.940} & 0.481 & 0.481 \\
Refiner         & 369.8 & 0.910 & 0.918 & 0.447 & 0.448 \\
LongLLMLingua   & 318.1 & 0.603 & 0.600 & 0.400 & 0.399 \\
EXIT            & 43.4   & 0.856 & 0.858 & 0.795 & 0.796 \\
RECOMP-Abs     & 76.1   & 0.924 & 0.916 & 0.768 & 0.764 \\
Provence        & 5.3    & 0.840 & 0.846 & 0.873 & 0.878 \\
RECOMP-Ext     & 2.5    & 0.893 & 0.896 & \underline{0.918} & \underline{0.921} \\
LEAN (Ours)            & \textbf{0.5} & \underline{0.916} & \underline{0.923} & $\textbf{0.941}^\ast$ & $\textbf{0.946}^\ast$ \\

\midrule
\multicolumn{6}{l}{\textit{Top-20}} \\
\midrule
CompAct         & 974.6  & \underline{0.951} & \underline{0.952} & 0.241 & 0.241 \\
Refiner         & 1,620.0 & 0.901 & 0.907 & 0.162 & 0.163 \\
LongLLMLingua   & 1,336.7 & 0.706 & 0.696 & 0.174 & 0.174 \\
EXIT            & 175.8  & 0.894 & 0.900 & 0.600 & 0.602 \\
RECOMP-Abs     & 79.9    & 0.927 & 0.931 & 0.763 & 0.764 \\
Provence        & 21.3    & 0.880 & 0.884 & 0.860 & 0.863 \\
RECOMP-Ext     & 10.1    & 0.862 & 0.887 & \underline{0.875} & \underline{0.893} \\
LEAN (Ours)            & \textbf{2.0} & \textbf{0.962} & $\textbf{0.961}^\ast$
                & $\textbf{0.968}^\ast$ & $\textbf{0.967}^\ast$ \\

\bottomrule
\end{tabular}
\caption{Trade-off analysis at different retrieval depths.}
\label{tab:tradeoff}
\end{table}

\subsection{Trade-off between Accuracy, CR, and Latency}
To analyze the balance among the three aspects more intuitively, we report two trade-off metrics. Quality--Compression Efficiency~(QCE) is the harmonic mean of answer-quality retention and normalized compression rate, while Compression Efficiency Score~(CES) further incorporates compression latency. The harmonic mean penalizes imbalance, ensuring that a low score on any component substantially reduces the overall metric~(Appendix C).

\begin{figure*}[t!]
\centering
\includegraphics[width=0.95\textwidth]{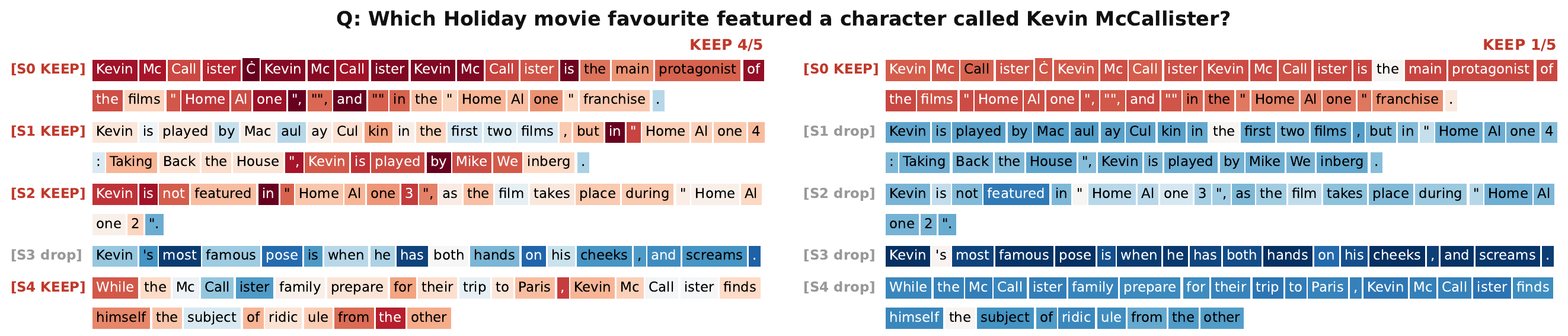}
\caption{Token-level decomposition of the keep(red) / drop(blue) decision before (left) and after (right) RL, on the same TriviaQA passage. Each token is shaded by its signed contribution to the sentence's decision margin (darker: larger contribution).}
\label{fig:ex}
\end{figure*}

As shown in Table~\ref{tab:tradeoff}, LEAN significantly outperforms all baselines in CES. The advantage becomes larger at top-20, where LEAN exceeds 0.96, whereas the strongest baseline remains below 0.894. These results again underscore that LEAN offers the most favorable balance in the triad of effective compression. Even after excluding the latency axis, LEAN remains competitive in QCE. Crucially, our margin widens with retrieval depth: CES increases from 0.94 to 0.97, while other baselines deteriorate. This advantage can be attributed to the goal-aligned reinforcement learning objective, which directly incorporates the quality--compression trade-off into the learning signal. By discouraging both indiscriminate deletion and excessive retention, LEAN learns a compression policy that effectively aligns with the underlying objective of context compression.

\subsection{Scalability \& Robustness}
To examine robustness as the retrieval set grows, we vary $k \in \{5, 10, 15, 20\}$ on 2Wiki in Figure~\ref{fig:scale}. We find that LEAN consistently improves EM as $k$ increases from 27.6 at $k=5$ to 28.5 at $k=20$, while remaining one of the highest CR across all cases. This contrasts with other baselines such as RECOMP variants~(Ext: 18.7 $\rightarrow$ 17.5; Abs: 20.1 $\rightarrow$ 19.2) and Refiner. In terms of efficiency, LEAN also achieves the lowest latency among all baselines. This consistent behavior positions LEAN as a practical and scalable approach for RAG applications.

\begin{table}[t]
\centering
\small
\setlength{\tabcolsep}{0.8mm}
\begin{tabular}{lcccccc}
\toprule
\textbf{Method}
& $\mathbf{Short_r}$
& $\mathbf{Sem_r}$
& $\mathbf{Sem_p}$
& $\mathbf{Sem_{F1}}$
& $\mathbf{Noise_r}$
& $\mathbf{SNR}$ \\
\midrule
CompAct
& 51.62
& 67.67
& 50.82
& 52.04
& 16.17
& 51.50 \\

Recomp-Abs
& 47.95
& 59.99
& 57.16
& 51.57
& \textbf{12.70}
& 47.29 \\

Refiner
& 63.27
& 75.11
& 53.33
& 56.29
& 20.93
& 54.18 \\

Recomp-Ext
& 42.30
& 55.46
& 49.04
& 45.85
& 16.06
& 39.40 \\

LEAN (Ours)
& \textbf{71.47}
& \textbf{79.60}
& \textbf{59.48}
& \textbf{57.68}
& 19.85
& \textbf{59.75} \\
\bottomrule
\end{tabular}
\caption{Evaluation results on QuoteSum.}
\label{tab:quotesum}
\end{table}

\subsection{Evidence Discrimination in Noisy Contexts}
Reader-based QA scores do not directly reveal whether the compressed context preserves the evidence underlying the answer. To directly evaluate whether a compressor preserves answer-supporting evidence, we employ QuoteSum as a reader-free benchmark, where each answer is annotated with its source quotation. Following the evaluation protocol of QuoteSum, we report semantic precision $\mathrm{Sem_p}$, semantic recall $\mathrm{Sem_r}$, and $\mathrm{Sem_{F1}}$, computed from the token overlap between the retained context and the human-annotated evidence spans. $\mathrm{Short_r}$ measures the recall of the short answer span. We additionally measure $\mathrm{Noise_r}$, the recall of distractor passages. $\mathrm{SNR}$, computed by subtracting $\mathrm{\mathrm{Noise_r}}$ from $\mathrm{Sem_r}$, is a net evidence-noise gap after discounting the distractor noise preserved in the compressed context.

For a focused comparison, we report the five compressors exhibiting the competitive compression rate in the main experiments. As shown in Table~\ref{tab:quotesum}, LEAN achieves the highest $\mathrm{Sem_r}$, $\mathrm{Short_r}$ and $\mathrm{Sem_{F1}}$. Although RECOMP-Abs attains the lowest $\mathrm{Noise_r}$, its lower $\mathrm{Sem_r}$ suggests that this comes at the cost of discarding useful evidence. By contrast, the highest score of LEAN in $\mathrm{SNR}$ highlights that LEAN performs reasonable pruning that distinguishes evidence from distractor noise without relying on indiscriminate retention.

\begin{figure}[t]
\centering
\includegraphics[width=0.9\linewidth]{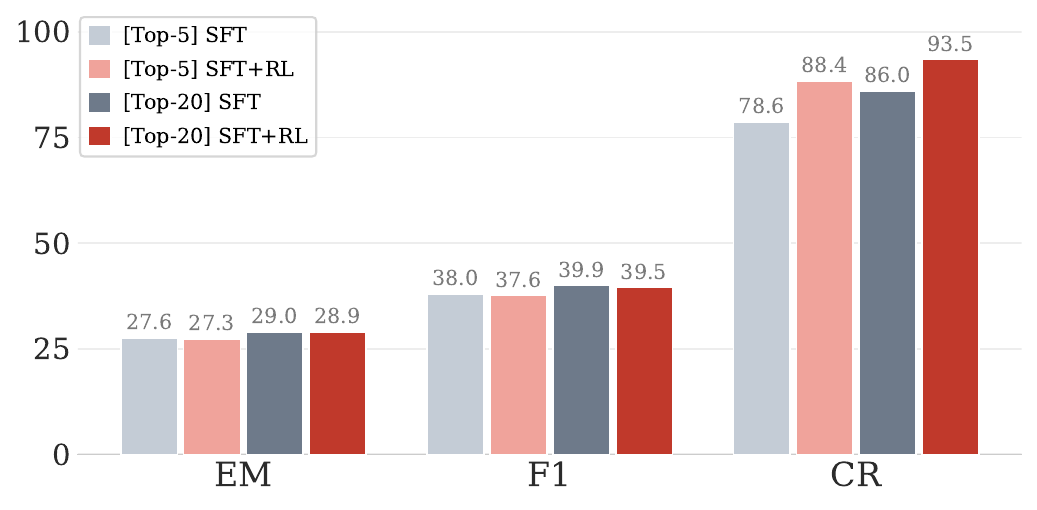}
\caption{Performance of the SFT and SFT+RL under Llama-3.1-8B-Instruct, macro-averaged over five benchmarks.}
\label{fig:ablation}
\end{figure}

\subsection{Ablation Study}
We further analyze the effect of our training stages in Figure~\ref{fig:ablation}. Warm-up training establishes a strong initial policy, but this largely stems from maintaining substantial contextual information. The subsequent RL stage directly optimizes the downstream compression objective, increasing the compression rate by 9.8\%p at top-5 and 7.5\%p at top-20 while yielding nearly lossless compression.

Figure~\ref{fig:ex} compares the warm-up SFT and RL-tuned models by visualizing each token's contribution to the sentence-level keep logit margin, computed by propagating its attention-weighted head representation through the output projection and classifier. For the given query, only the first sentence links \textit{Kevin McCallister} to the \textit{Home Alone} franchise, while the remaining sentences provide casting and additional details. The warm-up model follows a conservative selection policy, assigning relatively weak and diffuse contributions across the sentences. After RL, positive contributions become consistently concentrated on the first sentence, while the semantically related but unnecessary sentences receive stronger evidence for removal. This suggests that our goal-aligned RL does more than shift the decision boundary: it sharpens token-level evidence into a more coherent sentence-level relevance judgment.

\section{Conclusion}
In this paper, we propose LEAN, a lightweight context compression framework that directly optimizes the balance between evidence preservation and context reduction. We cast context compression as a policy optimization problem with a reward that combines reader performance and an adaptive compression penalty. Extensive experiments demonstrate that LEAN delivers a notable latency advantage and scales robustly across varying retrieval depths. Under substantial distractor noise, LEAN exhibits a strong capacity to isolate essential cues from misleading distractors. These findings underscore the value of our goal-aligned optimization strategy for developing practical and efficient context compression systems for RAG.


\bibliography{aaai2027}


\clearpage
\appendix
\section{Implementation Details}
\label{app:implementation}
\subsection{Training Configuration}
The warm-up supervised fine-tuning stage is conducted for one epoch with a global batch size of 512 and a maximum sequence length of 512. We use AdamW with a peak learning rate of $2\times10^{-5}$, a warmup ratio of 0.1, and a weight decay of 0.01. The compressor employs $M=8$ pooling heads, and label smoothing is set to 0.1.

For goal-aligned reinforcement learning, each optimization step collects $G=8$ rollouts for each of 16 queries, yielding 128 rollouts in total. All 128 rollouts contribute to a single gradient update, i.e., the effective RLOO batch size is 128 (16 queries $\times$ 8 rollouts), and the policy is updated for 10k steps. During this update, passages are forwarded in chunks of 64 for memory efficiency, which does not change the effective batch. We use a peak learning rate of $5\times10^{-6}$ with a cosine schedule and a warmup ratio of 0.05. The rollout temperature is set to $\tau=3.0$ to reduce deterministic selection after warm-up training and encourage sufficient exploration. This temperature is applied only during training, while inference uses greedy selection. The entropy coefficient is set to zero, and the frozen reader LLM is Llama-3.1-8B-Instruct.

\subsection{Multi-Head Attention Pooling}
We provide the full formal specification of the multi-head
attention pooling module. Let $H$ denote the encoder hidden
dimension and $M$ the number of pooling heads. For each token
$t$ belonging to sentence $s_{ij}$, its hidden state
$\mathbf{h}_{ijt}\in\mathbb{R}^{H}$ is partitioned into $M$
contiguous slices:
\begin{equation}
\mathbf{h}_{ijt}
=
\mathbf{h}_{ijt}^{(1)}
\mathbin{\|}\cdots\mathbin{\|}
\mathbf{h}_{ijt}^{(M)},
\qquad
\mathbf{h}_{ijt}^{(m)}\in\mathbb{R}^{H/M},
\end{equation}
where $\|$ denotes concatenation and $\mathbf{h}_{ijt}^{(m)}$ denotes the hidden-state slice of token $t$ assigned to pooling head $m$. Let $\mathcal{T}_{ij}$ denote the set of token indices belonging to $s_{ij}$. Using a learned head-specific query vector $\mathbf{v}_m\in\mathbb{R}^{H/M}$, we compute the token saliency score as
\begin{equation}
e_{ijt}^{(m)}
=
\frac{\mathbf{v}_m^\top\mathbf{h}_{ijt}^{(m)}}
{\sqrt{H/M}}
\end{equation}
The scores are normalized over the tokens in $s_{ij}$:
\begin{equation}
\alpha_{ijt}^{(m)}
=
\frac{\exp(e_{ijt}^{(m)})}
{\sum_{t'\in\mathcal{T}_{ij}}
\exp(e_{ijt'}^{(m)})}
\end{equation}
The output of head $m$ is
\begin{equation}
\mathbf{u}_{ij}^{(m)}
=
\sum_{t\in\mathcal{T}_{ij}}
\alpha_{ijt}^{(m)}
\mathbf{h}_{ijt}^{(m)}
\end{equation}
Finally, the outputs of all heads are concatenated and
projected to obtain the sentence representation:
\begin{equation}
\mathbf{z}_{ij}
=
\mathbf{W}_o
\left[
\mathbf{u}_{ij}^{(1)}
\mathbin{\|}\cdots\mathbin{\|}
\mathbf{u}_{ij}^{(M)}
\right],
\qquad
\mathbf{W}_o\in\mathbb{R}^{H\times H}.
\end{equation}
In our configuration, we set $M=8$ and $H=768$, yielding eight $96$-dimensional slices per token. To ensure stable training, we initialize every head query $\mathbf{v}_m$ to zero and the projection matrix $W_o$ to the identity matrix. Consequently, at initialization, all saliency scores are zero, resulting in a uniform distribution from the masked softmax. Under this initialization, the module is exactly equivalent to mean pooling. As training progresses, the model smoothly departs from this mean-pooling initialization as evidence-bearing tokens acquire non-zero saliency. This initialization provides a stable and unbiased starting point that preserves the sentence-level information contained in the mean of the encoder representations before learning token-specific preferences. It also prevents arbitrary early attention concentration, allowing the pooling module to gradually specialize toward evidence-bearing tokens during training.

\subsection{Pooling Head Ablation}
To quantify the benefits of the attention pooling module, we trained three warm-up models differing exclusively in their pooling operators: mean pooling, single-head attention ($M=1$), and multi-head attention ($M=8$). All other factors were strictly controlled and held constant. To prevent the RL objective from confounding the comparison, all models were evaluated at the end of the first epoch before the RL stage.

The sole objective of the warm-up stage is to provide the RL stage with an initial policy that already recognizes valid evidence. The desired degree of compression is not learned during this phase; instead, it is determined by the goal-aligned reward in the subsequent RL stage. Therefore, we evaluate and select the warm-up pooling configuration based strictly on downstream answer quality, reporting the EM and F1 scores in Table~\ref{tab:pooling}.

\begin{table}[t]
\centering
\setlength{\tabcolsep}{2pt}
\begin{tabular}{@{}lcccccc@{}}
\toprule
Pooling & NQ & TQA & HQA & 2Wiki & MuSiQue & Avg. \\
\midrule
\multicolumn{7}{l}{\textit{Exact match}} \\
\midrule
Mean & 30.75 & \textbf{57.58} & 28.41 & \textbf{16.25} & 4.80 & 27.56 \\
Attn.\ ($M{=}1$) & 29.60 & 57.35 & 27.74 & 16.01 & \textbf{5.01} & 27.14 \\
Attn.\ ($M{=}8$) & \textbf{31.33} & 57.57 & \textbf{28.58} & 16.07 & 4.59 & \textbf{27.63} \\
\midrule
\multicolumn{7}{l}{\textit{Token-level} F1} \\
\midrule
Mean & 43.65 & \textbf{68.10} & 40.27 & \textbf{26.45} & 11.32 & 37.96 \\
Attn.\ ($M{=}1$) & 42.27 & 67.87 & 39.67 & 26.22 & \textbf{11.87} & 37.58 \\
Attn.\ ($M{=}8$) & \textbf{44.06} & 68.02 & \textbf{40.50} & 26.27 & 11.45 & \textbf{38.06} \\
\bottomrule
\end{tabular}
\caption{Pooling ablation results~(top-5 retrieval, Llama-3.1-8B-Instruct reader).}
\label{tab:pooling}
\end{table}

The results show that multi-head attention with $M=8$ is the robust variant across both metrics, achieving the best average performance at EM ($27.63$) and F1 ($38.06$).

\subsection{Compressor Capacity}
We builds LEAN on ModernBERT-base. To further examine the effect of model scale, we repeat the entire pipeline with ModernBERT-large~($394.8$M parameters; hidden size $1024$, $28$ layers). For a fair comparison in same degree of compression rate, we restrict the comparison to methods whose compression rates are similar as those of LEAN-large~($86.99\%$ at top-5, $92.41\%$ at top-20); EXIT ($76.5$/$82.7$), Provence ($76.0$/$80.9$) and LongLLMLingua ($47.8$/$52.6$) operate at substantially lower compression rates and are therefore excluded. Baselines are ordered by compression rate. 

\begin{table}[t]
\centering
\small
\setlength{\tabcolsep}{3pt}
\begin{tabular}{@{}lrrcccc@{}}
\toprule
\multirow{2}{*}{Method} & \multirow{2}{*}{CR (\%)} & \multirow{2}{*}{Lat.\ (ms)} & \multicolumn{2}{c}{8B reader} & \multicolumn{2}{c}{70B reader} \\
\cmidrule(lr){4-5}\cmidrule(lr){6-7}
 & & & EM & F1 & EM & F1 \\
\midrule
\multicolumn{7}{l}{\textit{Top-5}} \\
\midrule
RECOMP-Ext   & 90.27 & 25.5 & 25.91 & 35.06 & 29.23 & 37.83 \\
RECOMP-Abs   & 89.85 & 761.2 & 26.34 & 35.74 & 27.66 & 36.88 \\
CompAct      & 89.35 & 3106.2 & 27.93 & 38.20 & 31.27 & 40.83 \\
Refiner      & 87.45 & 3698.2 & 27.28 & 37.59 & 31.55 & 41.53 \\
LEAN (base)  & 88.45 & \textbf{5.1} & 27.29 & 37.61 & 33.03 & 43.10 \\
LEAN (large) & 86.99 & 7.9 & \textbf{28.22} & \textbf{38.59} & \textbf{33.49} & \textbf{43.79} \\
\addlinespace[2pt]
\midrule
\multicolumn{7}{l}{\textit{Top-20}} \\
\midrule
RECOMP-Ext   & 97.67 & 101.6 & 24.97 & 33.84 & 28.06 & 36.40 \\
RECOMP-Abs   & 97.41 & 799.4 & 26.63 & 36.06 & 27.96 & 37.18 \\
CompAct      & 96.30 & 9746.4 & 28.46 & 38.44 & 31.11 & 40.14 \\
Refiner      & 94.04 & 16200.5 & 26.29 & 35.91 & 30.75 & 40.10 \\
LEAN (base)  & 93.48 & \textbf{20.7} & 28.89 & 39.50 & 34.15 & 44.64 \\
LEAN (large) & 92.41 & 32.4 & \textbf{29.71} & \textbf{40.41} & \textbf{34.55} & \textbf{45.25} \\
\addlinespace[2pt]
\bottomrule
\end{tabular}
\caption{Macro-averaged performance over the five open-domain QA benchmarks. Bold marks the best compressor per column.}
\label{tab:backbone}
\end{table}

Table~\ref{tab:backbone} compares the two compressor scales with baselines. At comparable compression rates, LEAN-large consistently achieves higher EM and F1 across both retrieval depths and reader scales, demonstrating the benefit of increased compressor capacity. In contrast, LEAN-base requires only about 64\% of the latency of LEAN-large, providing a substantial efficiency advantage while retaining competitive answer quality. These results reveal a clear trade-off between the stronger performance of the larger compressor and the lightweight efficiency of the base model.

\section{Dataset Statistics}
\label{app:data}

\subsection{Warm-up Training Set}
Mostly, instances in the HotpotQA training set provide two gold documents containing the supporting facts together with eight distractor documents. To construct a balanced labeled dataset, we retain all positive documents and randomly downsample negative documents. We additionally assign a keep label to a sentence in a gold document if it contains the ground-truth answer string and no annotated supporting sentence already covers that answer span. Purely numeric answers, such as years and counts, are excluded from this rule, since a bare number matches by coincidence far too often and would inject label noise.

\subsection{RL Training Set}
The RL training set mixes HotpotQA with the DPR train split of Natural Questions. We discard every query that the frozen reader answers correctly without any retrieved context~(context-dependent filtering). Such queries can be solved from the reader's parametric knowledge, so compression decisions fro such queries can obscure the learning signal. After filtering, the training set contains $70{,}601$ HotpotQA and $47{,}552$ Natural Questions queries, i.e.\, $118{,}153$ episodes in total. Table~\ref{tab:data_stat} shows the counts through the full pipeline for the warm-up and RL stages together.

\begin{table}[t]
\centering
\small
\setlength{\tabcolsep}{4pt}
\begin{tabular}{@{}lccc@{}}
\toprule
Stage & Queries & Documents & Sentences \\
\midrule
\multicolumn{4}{l}{\textit{Warm-up SFT training set} (HotpotQA fullwiki train)} \\
Raw (2 gold + 8 distr.) & 90{,}447 & 899{,}667 & 3{,}703{,}344 \\
\ \ + distractor downsampling & 90{,}447 & 361{,}788 & 1{,}368{,}495 \\
\ \ + answer-span aug.\ \textbf{(Final)} & 90{,}447 & 361{,}788 & 1{,}368{,}495 \\
\midrule
\multicolumn{4}{l}{\textit{RL training set}} \\
HotpotQA train queries & 90{,}447 & --- & --- \\
\ \ + Contriever top-5 & 90{,}447 & 452{,}235 & 2{,}495{,}632 \\
\ \ + context-dep.\ filter & 70{,}601 & 353{,}005 & 1{,}947{,}657 \\
NQ (DPR) train queries & 58{,}880 & --- & --- \\
\ \ + Contriever top-5 & 58{,}880 & 294{,}400 & 1{,}575{,}020 \\
\ \ + context-dep.\ filter & 47{,}552 & 237{,}760 & 1{,}273{,}550 \\
Mixture \textbf{(Final)} & 118{,}153 & 590{,}765 & 3{,}221{,}207 \\
\bottomrule
\end{tabular}
\caption{Data volume at each construction stage of the warm-up SFT corpus and the RL training set. Rows marked \textbf{(Final)} denote the datasets used for training.}
\label{tab:data_stat}
\end{table}

\subsection{Retrieval}
All retrieval uses Contriever-MSMARCO over the December 2018 Wikipedia dump~(the standard 100-word passage split). Passages are sentence-split with spaCy and each sentence is prefixed with its document title, matching the same input format used by the compressor at inference time.

\section{Evaluation Details}
\label{app:eval}

\subsection{Protocol}

\paragraph{Data.} Table~\ref{tab:splits} lists the exact evaluation sets. TriviaQA is evaluated on the open-domain (unfiltered) \emph{test} split of $11{,}313$ questions used throughout the open-domain QA literature, not on the reading-comprehension split of the same name. MuSiQue is evaluated on the \emph{full} development set, which includes the unanswerable half; this is the reason absolute EM on MuSiQue is low for every method, including the uncompressed baseline.

\begin{table}[t]
\centering
\begin{tabular}{@{}llr@{}}
\toprule
Benchmark & Split & \# Questions \\
\midrule
NQ & dev & 8{,}757 \\
TriviaQA & test (open) & 11{,}313 \\
HotpotQA & dev & 7{,}405 \\
2Wiki & dev & 12{,}576 \\
MuSiQue & dev (full) & 4{,}834 \\
\bottomrule
\end{tabular}
\caption{Evaluation splits and sizes.}
\label{tab:splits}
\end{table}

\paragraph{Baselines.}
The baseline hyperparameters are listed in Table~\ref{tab:baseline-hparams}. For each method, we use the officially recommended values from its original paper or official implementation. Note that some baselines (e.g., CompAct/Refiner) does not support adjustable compression budgets.

\begin{table*}[t]
\centering
\small
\begin{tabular}{lll}
\toprule
\textbf{Method} & \textbf{Compressor} & \textbf{Hyperparameters} \\
\midrule
CompAct         & \texttt{cwyoon99/CompAct-7b}                    & segment\_size $=5$, max\_new\_tokens $=500$ \\
Refiner         & \texttt{al1231/Refiner-7B}         & max\_new\_tokens $=1024$ \\
LongLLMLingua   & \texttt{NousResearch/Llama-2-7b-hf}             & rate $=0.5$, budget $=+100$, dynamic ratio $=0.4$ \\
EXIT            & \texttt{doubleyyh/exit-gemma-2b}   & $\tau = 0.5$ \\
RECOMP-Abs      & \texttt{fangyuan/*\_abstractive}$^{\dagger}$    & beams $=4$, max length $=200$ \\
Provence        & \texttt{naver/provence-reranker-debertav3-v1}   & $\tau = 0.1$ \\
RECOMP-Ext      & \texttt{fangyuan/*\_extractive\_compressor}$^{\dagger}$ & n\_sentences $=2$ \\
\bottomrule
\end{tabular}
\caption{Hyperparameters of the compression baselines. All values follow each method's official default.
$^{\dagger}$Dataset-specific checkpoints (\texttt{*} $\in$ \{\texttt{nq}, \texttt{tqa}, \texttt{hotpotqa}\}).}
\label{tab:baseline-hparams}
\end{table*}

\paragraph{Readers.} We evaluate with Llama-3.1-8B-Instruct and Llama-3.3-70B-Instruct served through vLLM in bfloat16 with a maximum sequence length of $8{,}192$. For inference, we use greedy decoding (temperature = 0).

\paragraph{RAG prompt.} Full prompt templates for QA tasks are provided in Table~\ref{tab:rag-prompt}. Following prior work, EXIT, we use the same prompt template across all baselines, benchmarks, retrieval depths, and reader scales to ensure a fair comparison. Thus, the only component that varies across rows in our result tables is the text substituted into \texttt{{context}}. The two placeholders are filled with the compressor output and the question, respectively; the resulting pair of messages is then wrapped in the reader's native chat template before generation, with no method-specific instruction added. The same prompt is also used to compute the reward during RL, ensuring that the reader operates under identical prompting conditions during training and evaluation.

\begin{table}[t]
\centering
\begin{tabular}{@{}lp{0.62\columnwidth}@{}}
\toprule
Role & Content \\
\midrule
\texttt{system} &
\texttt{Context information is below.}\newline
\texttt{---------------------}\newline
\texttt{\{context\}}\newline
\texttt{---------------------}\newline
\texttt{Given the context information and not prior knowledge, answer the query. Do not provide any explanation.} \\
\addlinespace
\texttt{user} &
\texttt{Query: \{question\}}\newline
\texttt{Answer:} \\
\bottomrule
\end{tabular}
\caption{The prompt template used by the reader models for QA task.}
\label{tab:rag-prompt}
\end{table}

\paragraph{Metrics.} Compression rate is measured with the \emph{reader's} tokenizer rather than each compressor's own, so that the reported reduction corresponds to tokens the reader actually consumes and is comparable across methods that tokenize differently. Latency is the wall-clock time of the compression call divided by the number of samples; model loading and reader inference are excluded. EM and F1 use the same normalisation as the training reward.

\paragraph{Trade-off Metrics.}
To show the trade-off among answer quality, compression rate, and latency, we define two metrics based on the harmonic mean, which penalizes imbalance strongly among their components. For each dataset and top-$k$ setting, the uncompressed \textit{Raw} run serves as the reference. We define
\begin{equation}
\rho=\frac{Q}{Q_{\mathrm{raw}}},\qquad
\gamma=\mathrm{CR},\qquad
\nu=\frac{1}{1+\ell}.
\end{equation}
Each component is defined as follows:
\begin{itemize}
    \item $\rho$ denotes answer-quality retention relative to \textit{Raw},
    where $Q\in\{\mathrm{EM},\mathrm{F1}\}$ is the answer score.
    \item $\gamma$ denotes the token reduction rate measured with the reader tokenizer. Here, $\gamma \in [0,1]$ denotes CR expressed as a proportion rather than a percentage.
    \item $\nu$ denotes the latency-based speed score, where $\ell$ is the
    per-sample compression latency in seconds. 
\end{itemize}
We then compute
\begin{equation}
\mathrm{QCE}
=
\frac{2\rho\gamma}{\rho+\gamma},
\qquad
\mathrm{CES}
=
\frac{3}{\rho^{-1}+\gamma^{-1}+\nu^{-1}}.
\end{equation}
QCE captures the quality--compression trade-off, while CES additionally accounts for compression latency. Both metrics are computed for each method, dataset, and top-$k$ setting and macro-averaged across the adopted open-domain QA benchmarks. We do not cap $\rho$ at $1$, allowing the metrics to reflect cases in which compression improves answer quality by removing distracting context.

\subsection{The QuoteSum Probe}
QuoteSum provides each question with multiple source passages and independently written semi-extractive answers that quote supporting spans. These annotations make the dataset suitable for reader-free evidence evaluation for two reasons.

\begin{table*}[t]
\centering
\setlength{\tabcolsep}{3pt}
\begin{tabular}{lccccccc}
\toprule
Method & $\mathrm{Sem}_{\mathrm{r}}$ & $\mathrm{Short}_{\mathrm{r}}$ & $\mathrm{Sem}_{\mathrm{F1}}$ & $\mathrm{Sem}_{\mathrm{p}}$ & $\mathrm{Noise}_{\mathrm{r}}$ & CR & Lat. \\
\midrule
\textit{Raw}    & 99.94 & 99.63 & 26.22 & 15.56 & 100.00 & 0.00 & - \\
\midrule
CompAct        & 67.67 & 51.62 & 52.04 & 50.82 & 16.17 & 83.03 & 2469.5 \\
Refiner        & 75.11 & 63.27 & 56.29 & 53.33 & 20.93 & 80.88 & 2474.1 \\
LongLLMLingua  & 84.71 & 72.71 & 28.03 & 17.60 & 61.39 & 30.32 & 2275.3 \\
EXIT           & 91.08 & 89.00 & 55.45 & 48.53 & 36.62 & 70.85 & 302.5 \\
RECOMP-Abs     & 59.99 & 47.95 & 51.57 & 57.16 & \textbf{12.70} & 87.82 & 489.4 \\
Provence       & \textbf{98.76} & \textbf{94.72} & 49.08 & 35.25 & 46.88 & 56.38 & 43.5 \\
RECOMP-Ext     & 55.46 & 42.30 & 45.85 & 49.04 & 16.06 & 85.52 & 19.5 \\
\textbf{LEAN (Ours)} & 79.60 & 71.47 & \textbf{57.68} & \textbf{59.48} & 19.85 & 78.25 & \textbf{6.9} \\
\midrule
\textit{Oracle} & 99.58 & 71.83 & 69.08 & 59.72 & 13.83 & 77.47 & - \\
\bottomrule
\end{tabular}
\caption{Extended results on the QuoteSum. All metrics are percentages; latency in ms.}
\label{tab:quotesum-full}
\end{table*}

\begin{table}[t]
\centering
\begin{tabular}{lr}
\toprule
Statistic & Value \\
\midrule
Questions & 327 \\
Passages per question & 3.69 \\
Human references per question & 2.93 \\
Quoted span words per reference & 40.4 \\
Questions with $\geq 1$ noise source & 94 (28.7\%) \\
\bottomrule
\end{tabular}
\caption{QuoteSum PAQ test subset.}
\label{tab:quotesum-stats}
\end{table}

First, the references were written independently of the automatically collected short answers. Annotators were shown the question and all source passages, but not the scraped answers produced by the data-construction pipeline. This reduces the risk that the evidence annotations simply inherit errors or biases from an automatic QA system. Annotators quoted only the spans they considered necessary to support the answer without the need to use every passage. If a passage did not provide useful evidence, an annotator could simply select no span from it, even though that passage remained part of the dataset input. Therefore, source passages left unquoted by all annotators can be treated as a human-validated distractor rather than a missing annotation.

Second, these distractors are challenging rather than trivially irrelevant. Each source was initially selected as a plausible answer-bearing passage by an automatic QA pipeline and survived multiple filtering steps. Consequently, an unquoted passage is not necessarily unrelated to the question. It may contain topically relevant and answer-like information because it was initially selected as a plausible answer source by an automatic QA system. However, human annotators ultimately judged that it did not provide valid evidence for the answer. QuoteSum therefore serves as a noise-intensive environments and test whether a compressor can distinguish genuinely supporting evidence from plausible but misleading distractors, rather than merely filtering out obviously irrelevant passages.

\paragraph{Scoring system.} Since the evidence required for a query is not uniquely determined, references may contain different but equally valid supporting spans. QuoteSum mostly provides multiple references for each question, with each annotator selecting the spans they consider necessary to support the answer. Evaluating a compressor against only one reference would therefore make its score overly dependent on a single annotator's selection criteria and could penalize evidence accepted by another annotator. We accordingly follow QuoteSum's official aggregation, which maximizes each metric over the available references \emph{independently} for each measure: precision, recall and F1 are each maximised separately, so a reported precision and recall need not originate from the same reference.

\paragraph{Subset and statistics.} We use only the PAQ portion of the test split, $327$ questions. The remaining portion derives from NQ/AmbigQA and may overlap our RL training data. Table~\ref{tab:quotesum-stats} shows the statistics of QuoteSum. Each question contains $3.69$ passages on average, making the probe a genuine multi-passage selection problem: identifying which passage contains the evidence is itself part of the task. Each question carries $2.93$ human references, so the evidence annotation aggregate the judgments of approximately three annotators rather than relying on a single annotation; in particular a passage counts as noise only if every writer declined to quote it, which makes the distractor definition a conservative one. Moreover, each reference quotes only $40.4$ of the $378.1$ input words on average. A \emph{noise source} is a passage that no human reference quotes; $28.7\%$ of the questions contain at least one, enabling the probe to evaluate a compressor’s ability to filter plausible distractors.

\section{Extended Results}
\label{app:full}

\subsection{Open-domain QA Results}
We further report token-level F1 scores from the main experiment in Table~\ref{tab:full-f1}. Tables~\ref{tab:ci-cr} and~\ref{tab:ci-em} provide the 95\% confidence intervals of Compression Rate and Exact Match, estimated from 10,000 bootstrap samples obtained by resampling evaluation queries with replacement.

\begin{table*}[t]
\centering
\small
\setlength{\tabcolsep}{3pt}
\begin{tabular}{clccccccccccccc}
\toprule
\multirow{2}{*}{}
& \multirow{2}{*}{Method}
& \multirow{2}{*}{Size}
& \multicolumn{6}{c}{Llama-3.1-8B-Instruct}
& \multicolumn{6}{c}{Llama-3.3-70B-Instruct} \\
\cmidrule(lr){4-9}\cmidrule(lr){10-15}
& & & NQ & TQA & HQA & 2Wiki & MuSiQue & Avg.
& NQ & TQA & HQA & 2Wiki & MuSiQue & Avg. \\
\midrule
\multicolumn{15}{l}{\textit{Top-5}} \\
\midrule
& \textit{Raw} & -- 
& 45.80 & 69.06 & 39.41 & 27.27 & 11.79 & 38.67
& 48.95 & 74.63 & 46.22 & 31.90 & 15.80 & 43.50 \\
\multirow{4}{*}{\rotatebox[origin=c]{90}{$>1$B}}
& CompAct & 7B
& 44.72 & 67.79 & 40.32 & 26.03 & 12.12 & 38.20
& 44.64 & 70.65 & 45.21 & 29.27 & 14.36 & 40.83 \\
& Refiner & 7B
& 43.85 & 68.00 & 39.63 & 25.09 & 11.39 & 37.59
& 44.84 & 72.37 & 45.34 & 30.92 & 14.19 & 41.53 \\
& LongLLMLingua & 7B
& 42.24 & 67.95 & 38.31 & 25.71 & 11.41 & 37.12
& 44.67 & 73.00 & 44.81 & 29.62 & 14.92 & 41.40 \\
& EXIT & 2B
& 44.00 & 67.97 & 40.38 & 25.77 & 11.57 & 37.94
& 46.21 & 72.24 & 46.30 & 32.01 & 14.73 & 42.30 \\
\cmidrule(lr){2-15}
\multirow{4}{*}{\rotatebox[origin=c]{90}{$<1$B}}
& RECOMP-Abs & 0.8B
& 44.25 & 63.12 & 35.61 & 23.47 & 12.23 & 35.74
& 44.47 & 64.09 & 38.07 & 25.25 & 12.51 & 36.88 \\
& Provence & 0.4B
& 45.51 & 68.90 & 38.86 & 24.29 & 11.06 & 37.72
& 48.27 & 73.97 & 45.11 & 30.08 & 14.99 & 42.48 \\
& RECOMP-Ext & 0.2B
& 44.18 & 65.51 & 33.38 & 21.36 & 10.84 & 35.05
& 43.40 & 69.53 & 38.46 & 24.51 & 13.27 & 37.83 \\
& LEAN (Ours) & 0.1B
& 43.48 & 67.55 & 40.11 & 25.79 & 11.12 & 37.61
& 45.31 & 73.78 & 47.00 & 33.56 & 15.83 & 43.10 \\
\midrule
\multicolumn{15}{l}{\textit{Top-20}} \\
\midrule
& \textit{Raw} & --
& 47.06 & 71.58 & 41.22 & 29.48 & 12.38 & 40.34
& 54.06 & 78.52 & 50.87 & 39.27 & 19.26 & 48.40 \\
\multirow{4}{*}{\rotatebox[origin=c]{90}{$>1$B}}
& CompAct & 7B
& 45.83 & 68.31 & 41.05 & 25.64 & 11.36 & 38.44
& 45.45 & 70.87 & 43.53 & 27.80 & 13.03 & 40.14 \\
& Refiner & 7B
& 39.62 & 66.58 & 37.72 & 25.14 & 10.50 & 35.91
& 41.62 & 70.90 & 43.12 & 31.22 & 13.61 & 40.09 \\
& LongLLMLingua & 7B
& 46.04 & 71.10 & 41.45 & 28.92 & 12.12 & 39.93
& 50.85 & 77.15 & 50.00 & 36.27 & 17.95 & 46.44 \\
& EXIT & 2B
& 45.51 & 69.55 & 42.12 & 27.62 & 13.12 & 39.58
& 49.91 & 74.80 & 48.52 & 34.32 & 16.48 & 44.81 \\
\cmidrule(lr){2-15}
\multirow{4}{*}{\rotatebox[origin=c]{90}{$<1$B}}
& RECOMP-Abs & 0.8B
& 45.07 & 64.02 & 36.56 & 22.89 & 11.77 & 36.06
& 45.23 & 65.04 & 38.89 & 24.47 & 12.26 & 37.18 \\
& Provence & 0.4B
& 46.94 & 70.44 & 40.34 & 26.23 & 12.86 & 39.36
& 51.00 & 75.95 & 46.50 & 32.12 & 17.17 & 44.55 \\
& RECOMP-Ext & 0.2B
& 42.21 & 64.53 & 32.02 & 20.31 & 10.11 & 33.84
& 41.00 & 68.74 & 37.10 & 23.12 & 12.06 & 36.40 \\
& LEAN (Ours) & 0.1B
& 45.37 & 68.82 & 42.94 & 27.38 & 13.00 & 39.50
& 47.96 & 74.24 & 49.63 & 34.36 & 16.98 & 44.64 \\
\bottomrule
\end{tabular}
\caption{Token-level F1 results in five open-domain QA benchmarks.}
\label{tab:full-f1}
\end{table*}

\begin{table*}[t]
\centering
\small
\setlength{\tabcolsep}{3pt}
\begin{tabular}{cllccccc}
\toprule
 & Method & Size & NQ & TQA & HQA & 2Wiki & MuSiQue \\
\midrule
\multicolumn{8}{l}{\textit{Top-5}} \\
\midrule
\multirow{4}{*}{\rotatebox[origin=c]{90}{$>$ 1B}} & CompAct & 7B & 88.81 [88.75, 88.87] & 88.90 [88.84, 88.95] & 89.43 [89.36, 89.50] & 90.73 [90.67, 90.78] & 88.89 [88.81, 88.98] \\
 & Refiner & 7B & 81.74 [81.39, 82.09] & 84.19 [83.88, 84.49] & 89.05 [88.80, 89.30] & 91.71 [91.57, 91.84] & 90.57 [90.26, 90.87] \\
 & LongLLMLingua & 7B & 47.83 [47.72, 47.94] & 48.22 [48.13, 48.31] & 47.37 [47.27, 47.46] & 47.22 [47.14, 47.29] & 48.43 [48.30, 48.55] \\
 & EXIT & 2B & 67.96 [67.71, 68.21] & 74.81 [74.57, 75.05] & 76.67 [76.36, 76.97] & 81.89 [81.65, 82.12] & 81.11 [80.75, 81.47] \\
\cmidrule(lr){2-8}
\multirow{4}{*}{\rotatebox[origin=c]{90}{$<$ 1B}} & RECOMP-Abs & 0.8B & 91.67 [91.63, 91.71] & 93.52 [93.49, 93.55] & 87.92 [87.77, 88.07] & 89.34 [89.24, 89.44] & 86.80 [86.62, 86.99] \\
 & Provence & 0.4B & 68.88 [68.53, 69.23] & 70.78 [70.48, 71.07] & 76.60 [76.24, 76.96] & 80.73 [80.48, 80.98] & 82.83 [82.40, 83.26] \\
 & RECOMP-Ext & 0.2B & 90.28 [90.21, 90.36] & 90.70 [90.63, 90.78] & 90.16 [90.08, 90.25] & 90.11 [90.04, 90.18] & 90.07 [89.97, 90.18] \\
 & LEAN (Ours) & 0.1B & 83.13 [82.90, 83.36] & 86.33 [86.12, 86.53] & 87.51 [87.28, 87.73] & 92.68 [92.56, 92.80] & 92.59 [92.36, 92.83] \\
\midrule
\multicolumn{8}{l}{\textit{Top-20}} \\
\midrule
\multirow{4}{*}{\rotatebox[origin=c]{90}{$>$ 1B}} & CompAct & 7B & 96.43 [96.40, 96.47] & 96.55 [96.52, 96.58] & 96.33 [96.29, 96.36] & 96.60 [96.58, 96.63] & 95.57 [95.53, 95.62] \\
 & Refiner & 7B & 89.92 [89.73, 90.11] & 92.64 [92.49, 92.79] & 95.84 [95.73, 95.95] & 96.66 [96.60, 96.72] & 95.15 [94.98, 95.32] \\
 & LongLLMLingua & 7B & 52.60 [52.57, 52.63] & 52.50 [52.48, 52.53] & 52.78 [52.75, 52.81] & 52.84 [52.82, 52.87] & 52.50 [52.46, 52.53] \\
 & EXIT & 2B & 72.12 [71.92, 72.31] & 81.10 [80.92, 81.28] & 85.37 [85.16, 85.59] & 89.16 [89.01, 89.30] & 85.64 [85.38, 85.91] \\
\cmidrule(lr){2-8}
\multirow{4}{*}{\rotatebox[origin=c]{90}{$<$ 1B}} & RECOMP-Abs & 0.8B & 97.88 [97.87, 97.89] & 98.37 [98.36, 98.37] & 96.88 [96.84, 96.92] & 97.32 [97.29, 97.34] & 96.63 [96.58, 96.68] \\
 & Provence & 0.4B & 74.36 [74.07, 74.64] & 77.28 [77.05, 77.51] & 83.09 [82.84, 83.34] & 84.60 [84.43, 84.76] & 85.36 [85.03, 85.68] \\
 & RECOMP-Ext & 0.2B & 97.58 [97.56, 97.60] & 97.85 [97.84, 97.87] & 97.64 [97.62, 97.66] & 97.67 [97.65, 97.69] & 97.62 [97.60, 97.65] \\
 & LEAN (Ours) & 0.1B & 88.05 [87.88, 88.20] & 92.20 [92.08, 92.32] & 94.34 [94.22, 94.44] & 97.28 [97.23, 97.33] & 95.54 [95.40, 95.68] \\
\bottomrule
\end{tabular}%
\caption{Compression Rate with 95\% confidence intervals. CR is a property of the compressor output and both readers share the Llama-3 tokenizer, so it is identical across the two reader blocks of Table 1 and the reader axis is collapsed here; only top-$k$ is resolved. All values in \%.}
\label{tab:ci-cr}
\end{table*}

\subsection{QuoteSum Results}
Table~\ref{tab:quotesum-full} shows every method together with the compression rate and compression latency during inference. The table also reports a sentence-level \emph{oracle}: the compressor that keeps exactly those sentences carrying a human-quoted span and drops every other sentence. It recovers $99.6\%$ span recall by construction, and its compression rate of 77.5\% represents the maximum reduction achievable while retaining nearly all annotated evidence at the sentence level. Thus, the oracle compression rate provides a reference point for distinguishing redundancy removal from evidence removal.

\paragraph{Compression relative to the oracle budget.}
Methods that compress beyond the oracle budget generally sacrifice evidence recall, whereas those that compress less preserve more evidence by retaining additional content. Refiner, CompAct, RECOMP-Ext, and RECOMP-Abs exceed the oracle's $77.47\%$ CR by $3.41$ to $10.35$ percent points, but their semantic recall falls to $55.46$--$75.11$, indicating that the additional reduction is obtained partly by discarding core evidence. 

In contrast, Provence achieves the highest semantic recall among compressors at $98.76$, but with a substantially lower CR of $56.38\%$ and a lower $\mathrm{Sem_{F1}}$ of $49.08$, suggesting that its recall is supported by greater retention rather than more selective compression. LongLLMLingua shows the same tendency more strongly, retaining high semantic recall at only $30.32\%$ CR while also preserving the most distractor content, with a noise recall of $61.39$. Conversely, RECOMP-Abs attains the lowest noise recall, but its semantic recall of $59.99$ suggests that supporting evidence is removed along with distractors.

\paragraph{LEAN closely matches the oracle operating point.}
LEAN achieves a CR of $78.25\%$, only $0.78$ percentage points above the oracle and closer to its compression budget than any baseline. At this near-oracle operating point, LEAN attains the highest semantic precision and SemF1 among compressors, reaching $59.48$ and $57.68$, respectively. Its semantic precision is also close to the oracle's $59.72$. This shows that LEAN converts a nearly identical compression budget into substantially more selective evidence preservation than competing methods, rather than improving one metric through excessive retention or aggressive deletion. LEAN reaches this operating point with only $6.9$\,ms of latency, substantially faster than all baselines.

\subsection{Threshold Ablation}
\label{app:sft-threshold}

To investigate whether the benefits of RL can be achieved simply by increasing the decision threshold of the SFT model, we compare threshold adjustment with RL-based policy optimization. While both approaches can increase compression, threshold adjustment operates on the fixed sentence relevance scores learned during SFT, whereas RL directly 
optimizes the sentence selection policy for downstream answer quality and compression. Specifically, we use the exact SFT checkpoint that initializes RL and retain a sentence only if $p_{ij} > \delta$. We compare the default decision ($\delta=0.5$) with a higher 
threshold ($\delta=0.8$), while LEAN (SFT+RL) uses its default greedy decision.

\begin{table*}[t]
\centering
\footnotesize
\setlength{\tabcolsep}{3.2pt}
\begin{tabular}{@{}lccccccccccccccc@{}}
\toprule
\multirow{2}{*}{Method} & \multicolumn{3}{c}{NQ} & \multicolumn{3}{c}{TQA} & \multicolumn{3}{c}{HQA} & \multicolumn{3}{c}{2Wiki} & \multicolumn{3}{c}{Avg.} \\
\cmidrule(lr){2-4}\cmidrule(lr){5-7}\cmidrule(lr){8-10}\cmidrule(lr){11-13}\cmidrule(lr){14-16}
 & EM & F1 & CR & EM & F1 & CR & EM & F1 & CR & EM & F1 & CR & EM & F1 & CR \\
\midrule
\multicolumn{16}{l}{\textit{Top-5}} \\
SFT ($\delta=0.5$) & 31.36 & 44.10 & 74.88 & 57.55 & 68.03 & 76.65 & 28.62 & 40.45 & 77.11 & 15.99 & 26.18 & 82.41 & 33.38 & 44.69 & 77.76 \\
SFT ($\delta=0.8$) & 27.86 & 39.96 & 91.36 & 57.09 & 67.11 & 89.89 & 27.47 & 39.40 & 89.33 & 15.33 & 25.33 & 92.12 & 31.94 & 42.95 & 90.67 \\
\textbf{LEAN (SFT+RL)} & 30.91 & 43.48 & 83.13 & 57.07 & 67.55 & 86.33 & 28.20 & 40.11 & 87.51 & 15.85 & 25.79 & 92.68 & 33.01 & 44.23 & 87.41 \\
\midrule
\multicolumn{16}{l}{\textit{Top-20}} \\
SFT ($\delta=0.5$) & 32.13 & 45.68 & 80.79 & 58.76 & 69.56 & 84.18 & 30.52 & 42.61 & 87.03 & 18.08 & 28.43 & 90.76 & 34.87 & 46.57 & 85.69 \\
SFT ($\delta=0.8$) & 29.01 & 41.50 & 94.37 & 57.48 & 67.91 & 94.44 & 30.16 & 42.17 & 95.20 & 16.60 & 26.59 & 96.80 & 33.31 & 44.54 & 95.20 \\
\textbf{LEAN (SFT+RL)} & 32.19 & 45.37 & 88.05 & 57.98 & 68.82 & 92.20 & 30.65 & 42.94 & 94.34 & 17.67 & 27.38 & 97.28 & 34.62 & 46.13 & 92.97 \\
\bottomrule
\end{tabular}
\caption{Effect of raising the SFT keep threshold $\delta$ (Llama-3.1-8B-Instruct
reader). Avg.\ is the macro average over the four benchmarks shown.}
\label{tab:sft-threshold}
\end{table*}

\paragraph{Effect of threshold adjustment.}
Table~\ref{tab:sft-threshold} shows that simply increasing the SFT threshold achieves higher compression at a substantial cost to answer quality. At top-5, raising $\delta$ from $0.5$ to $0.8$ reduces the average F1 by $1.74$ points, whereas LEAN increases CR by $9.65$ points with only a $0.46$-point reduction in F1. This advantage persists at top-20, where LEAN achieves a CR of $92.97$ while largely preserving the answer quality of the SFT checkpoint.

More importantly, RL exhibits a different compression behavior from threshold adjustment. Although threshold adjustment induces the largest additional compression in NQ, where answer quality deteriorates the most, RL increases compression more conservatively in NQ and more aggressively in HQA and 2Wiki. Notably, LEAN outperforms SFT ($\delta=0.8$) in EM, F1, and CR on 2Wiki at both retrieval depths. These results suggest that RL does not merely make the SFT selection policy more conservative, but instead modifies its compression behavior in a manner better aligned with downstream answer quality.

\begin{table}[t]
\centering
\footnotesize
\setlength{\tabcolsep}{2.2pt}
\begin{tabular}{@{}lccccccc@{}}
\toprule
Method & $\mathrm{Short}_{\mathrm{r}}$ 
& $\mathrm{Sem}_{\mathrm{r}}$ 
& $\mathrm{Sem}_{\mathrm{p}}$ 
& $\mathrm{Sem}_{\mathrm{F1}}$ 
& $\mathrm{Noise}_{\mathrm{r}}$ 
& SNR & CR \\
\midrule
SFT ($\delta=0.8$) 
& 55.42 & 63.18 & \textbf{68.47} & 50.23 
& \textbf{15.20} & 47.98 & \textbf{84.86} \\
\textbf{LEAN} 
& \textbf{71.47} & \textbf{79.60} & 59.48 & \textbf{57.68} 
& 19.85 & \textbf{59.75} & 78.25 \\
\bottomrule
\end{tabular}
\caption{QuoteSum evidence preservation under the raised threshold.}
\label{tab:sft-threshold-quotesum}
\end{table}

\paragraph{RL learns where to prune, not just how much.}
We further examine whether the benefits of RL extend to evidence preservation independently of the reader. As shown in Table~\ref{tab:sft-threshold-quotesum}, although increasing the SFT threshold improves semantic precision and reduces noise recall, it also 
substantially reduces the retention of human-annotated evidence. LEAN achieves considerably higher semantic recall ($79.60$ vs.\ $63.18$), semantic F1 ($57.68$ 
vs.\ $50.23$), and SNR ($59.75$ vs.\ $47.98$).

Taken together, these results suggest that the role of RL is not merely to increase compression, which can also be achieved through threshold adjustment, but to optimize what should be preserved under compression.

\subsection{End-to-End Latency}
\label{app:e2e}
Since a compressor also affects the cost of the reader by shortening its input, we further measure end-to-end (E2E) latency, defined as the sum of compression and reader latency per query. We use Llama-3.3-70B-Instruct with top-20 retrieval, where the cost of the reader is the largest in our setup. Reader latency is the wall-clock time of a batch of 500 queries divided by the number of queries, and compression latency is taken from Table~\ref{tab:main}. Results are averaged over TQA, HQA and 2Wiki.

\begin{figure}[t]
\centering
\includegraphics[width=\columnwidth]{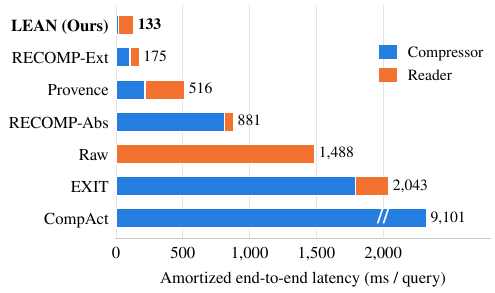}
\caption{Amortized E2E latency under Llama-3.3-70B-Instruct (top-20), averaged
over TQA, HQA and 2Wiki. The CompAct bar is truncated (//) for readability.}
\label{fig:e2e}
\end{figure}

Figure~\ref{fig:e2e} shows that the latency advantage of LEAN is maintained end-to-end. LEAN requires 133\,ms per query, the lowest among all measured methods: it is $11.2\times$ faster than Raw and $3.9\times$ faster than Provence. Compression accounts for only 21\,ms of this cost, so nearly all of the time saved on the reader is retained. In contrast, EXIT and CompAct are slower than Raw, as their compression overhead outweighs the reduction in reader cost. RECOMP-Ext is the closest method (175\,ms), but its average EM on the three benchmarks is 34.90, compared to 43.10 for LEAN. LEAN also outperforms Provence (41.49), so its E2E advantage over these lightweight compressors does not come at the expense of answer quality. Note that reader latency is measured under batched serving, so it also reflects the limited concurrency available for long inputs.

\begin{table*}[t]
\centering
\small
\setlength{\tabcolsep}{3pt}
\begin{tabular}{cllccccc}
\toprule
 & Method & Size & NQ & TQA & HQA & 2Wiki & MuSiQue \\
\midrule
\multicolumn{8}{l}{\textit{Llama-3.1-8B $\cdot$ Top-5}} \\
\midrule
\multirow{4}{*}{\rotatebox[origin=c]{90}{$>$ 1B}} & CompAct & 7B & 32.13 [31.17, 33.14] & 57.65 [56.75, 58.57] & 28.59 [27.55, 29.63] & 16.44 [15.78, 17.10] & 4.84 [4.26, 5.46] \\
 & Refiner & 7B & 31.21 [30.25, 32.20] & 57.26 [56.34, 58.17] & 27.83 [26.81, 28.85] & 15.65 [15.01, 16.28] & 4.43 [3.85, 5.03] \\
 & LongLLMLingua & 7B & 29.78 [28.83, 30.78] & 58.22 [57.33, 59.14] & 27.59 [26.58, 28.59] & 17.16 [16.51, 17.83] & 4.14 [3.58, 4.72] \\
 & EXIT & 2B & 30.88 [29.92, 31.87] & 57.47 [56.56, 58.39] & 28.63 [27.59, 29.64] & 15.63 [15.00, 16.27] & 4.88 [4.28, 5.50] \\
\cmidrule(lr){2-8}
\multirow{4}{*}{\rotatebox[origin=c]{90}{$<$ 1B}} & RECOMP-Abs & 0.8B & 31.93 [30.98, 32.96] & 52.75 [51.83, 53.68] & 24.62 [23.63, 25.60] & 17.65 [16.98, 18.33] & 4.76 [4.16, 5.38] \\
 & Provence & 0.4B & 32.11 [31.12, 33.10] & 58.46 [57.57, 59.37] & 27.28 [26.27, 28.31] & 15.00 [14.38, 15.63] & 4.36 [3.79, 4.94] \\
 & RECOMP-Ext & 0.2B & 33.00 [32.00, 33.98] & 55.86 [54.95, 56.78] & 23.65 [22.67, 24.63] & 12.72 [12.14, 13.29] & 4.30 [3.72, 4.88] \\
 & LEAN (Ours) & 0.1B & 30.91 [29.95, 31.91] & 57.07 [56.15, 58.00] & 28.20 [27.17, 29.21] & 15.85 [15.21, 16.48] & 4.41 [3.83, 4.99] \\
\midrule
\multicolumn{8}{l}{\textit{Llama-3.1-8B $\cdot$ Top-20}} \\
\midrule
\multirow{4}{*}{\rotatebox[origin=c]{90}{$>$ 1B}} & CompAct & 7B & 33.20 [32.24, 34.20] & 58.11 [57.23, 59.04] & 29.05 [27.99, 30.10] & 17.24 [16.58, 17.90] & 4.72 [4.12, 5.34] \\
 & Refiner & 7B & 27.85 [26.93, 28.80] & 56.17 [55.25, 57.08] & 26.67 [25.63, 27.68] & 16.29 [15.66, 16.93] & 4.45 [3.87, 5.05] \\
 & LongLLMLingua & 7B & 32.39 [31.40, 33.37] & 60.54 [59.64, 61.43] & 29.87 [28.83, 30.93] & 19.92 [19.20, 20.63] & 5.01 [4.39, 5.63] \\
 & EXIT & 2B & 31.77 [30.81, 32.75] & 58.52 [57.63, 59.43] & 30.32 [29.26, 31.36] & 17.22 [16.57, 17.88] & 5.75 [5.09, 6.41] \\
\cmidrule(lr){2-8}
\multirow{4}{*}{\rotatebox[origin=c]{90}{$<$ 1B}} & RECOMP-Abs & 0.8B & 32.57 [31.59, 33.55] & 53.65 [52.72, 54.58] & 25.56 [24.59, 26.56] & 16.86 [16.21, 17.52] & 4.51 [3.93, 5.11] \\
 & Provence & 0.4B & 32.95 [31.97, 33.92] & 59.69 [58.81, 60.60] & 28.95 [27.91, 29.98] & 16.83 [16.18, 17.50] & 5.48 [4.84, 6.14] \\
 & RECOMP-Ext & 0.2B & 31.54 [30.57, 32.52] & 55.39 [54.49, 56.30] & 22.48 [21.54, 23.42] & 11.79 [11.24, 12.35] & 3.64 [3.10, 4.18] \\
 & LEAN (Ours) & 0.1B & 32.19 [31.20, 33.18] & 57.98 [57.08, 58.90] & 30.65 [29.60, 31.69] & 17.67 [17.00, 18.33] & 5.96 [5.30, 6.62] \\
\midrule
\multicolumn{8}{l}{\textit{Llama-3.3-70B $\cdot$ Top-5}} \\
\midrule
\multirow{4}{*}{\rotatebox[origin=c]{90}{$>$ 1B}} & CompAct & 7B & 32.13 [31.18, 33.12] & 61.17 [60.28, 62.09] & 33.69 [32.59, 34.76] & 22.65 [21.92, 23.39] & 6.72 [6.04, 7.45] \\
 & Refiner & 7B & 31.30 [30.32, 32.28] & 62.24 [61.34, 63.14] & 33.69 [32.60, 34.76] & 24.36 [23.61, 25.12] & 6.16 [5.50, 6.87] \\
 & LongLLMLingua & 7B & 31.02 [30.04, 32.02] & 63.24 [62.34, 64.15] & 32.76 [31.67, 33.83] & 22.58 [21.85, 23.31] & 6.21 [5.52, 6.91] \\
 & EXIT & 2B & 32.02 [31.06, 32.99] & 62.34 [61.44, 63.24] & 34.14 [33.03, 35.22] & 26.17 [25.41, 26.93] & 6.79 [6.08, 7.51] \\
\cmidrule(lr){2-8}
\multirow{4}{*}{\rotatebox[origin=c]{90}{$<$ 1B}} & RECOMP-Abs & 0.8B & 31.91 [30.95, 32.92] & 54.07 [53.15, 54.99] & 27.24 [26.24, 28.24] & 20.13 [19.42, 20.84] & 4.96 [4.36, 5.59] \\
 & Provence & 0.4B & 33.55 [32.56, 34.54] & 64.00 [63.11, 64.87] & 33.17 [32.09, 34.23] & 23.18 [22.45, 23.93] & 6.00 [5.34, 6.68] \\
 & RECOMP-Ext & 0.2B & 32.65 [31.68, 33.64] & 60.77 [59.87, 61.66] & 28.20 [27.13, 29.21] & 18.73 [18.04, 19.41] & 5.79 [5.13, 6.45] \\
 & LEAN (Ours) & 0.1B & 32.02 [31.05, 32.98] & 63.86 [62.96, 64.75] & 34.65 [33.54, 35.73] & 27.64 [26.86, 28.42] & 6.97 [6.27, 7.70] \\
\midrule
\multicolumn{8}{l}{\textit{Llama-3.3-70B $\cdot$ Top-20}} \\
\midrule
\multirow{4}{*}{\rotatebox[origin=c]{90}{$>$ 1B}} & CompAct & 7B & 32.91 [31.94, 33.90] & 61.23 [60.35, 62.14] & 32.65 [31.56, 33.71] & 22.41 [21.67, 23.13] & 6.37 [5.67, 7.07] \\
 & Refiner & 7B & 29.10 [28.15, 30.07] & 61.32 [60.43, 62.22] & 31.84 [30.76, 32.91] & 24.99 [24.25, 25.74] & 6.52 [5.83, 7.22] \\
 & LongLLMLingua & 7B & 35.70 [34.70, 36.70] & 67.39 [66.53, 68.26] & 37.07 [35.95, 38.18] & 28.36 [27.56, 29.16] & 8.54 [7.78, 9.35] \\
 & EXIT & 2B & 34.53 [33.54, 35.55] & 64.52 [63.63, 65.41] & 35.81 [34.71, 36.91] & 27.82 [27.05, 28.63] & 7.67 [6.93, 8.44] \\
\cmidrule(lr){2-8}
\multirow{4}{*}{\rotatebox[origin=c]{90}{$<$ 1B}} & RECOMP-Abs & 0.8B & 32.42 [31.44, 33.42] & 55.06 [54.14, 55.99] & 28.16 [27.13, 29.17] & 19.20 [18.50, 19.90] & 4.94 [4.34, 5.56] \\
 & Provence & 0.4B & 35.65 [34.64, 36.69] & 65.81 [64.94, 66.69] & 34.22 [33.11, 35.33] & 24.44 [23.69, 25.21] & 7.82 [7.05, 8.59] \\
 & RECOMP-Ext & 0.2B & 30.83 [29.88, 31.80] & 60.33 [59.44, 61.22] & 26.90 [25.90, 27.90] & 17.48 [16.82, 18.15] & 4.74 [4.14, 5.36] \\
 & LEAN (Ours) & 0.1B & 33.57 [32.59, 34.57] & 63.86 [62.97, 64.74] & 36.88 [35.76, 37.96] & 28.55 [27.77, 29.33] & 7.88 [7.14, 8.67] \\
\bottomrule
\end{tabular}%
\caption{Exact Match with 95\% confidence intervals for every compressor cell of Table 1.}
\label{tab:ci-em}
\end{table*}

\end{document}